\documentclass[11pt]{article}
\usepackage{enumerate}
\usepackage{pdfsync}
\usepackage[OT1]{fontenc}

\usepackage[usenames]{color}
\usepackage{smile}
\usepackage{fullpage}
\usepackage[protrusion=true,expansion=true]{microtype}
\usepackage{pbox}
\usepackage{setspace}
\usepackage{tabularx}
\usepackage{float}
\usepackage{wrapfig,lipsum}
\usepackage{enumitem}
\usepackage{microtype}
\usepackage{graphicx}
\usepackage{subfigure}
\usepackage{enumerate}
\usepackage{enumitem}
\usepackage{pgfplots}
\pgfplotsset{compat=1.16}
\usetikzlibrary{arrows,shapes,decorations.pathmorphing,automata,backgrounds,petri}
\usepackage{booktabs} 

\newcommand{\regret}{\mathrm{Regret}}
\newcommand{\Unif}{\text{Unif}}

\newcommand{\KL}{\operatorname{KL}}
\newcommand{\kl}[2]{\ensuremath{{\mathsf{KL}}\left(#1\|#2\right)}}
\newcommand{\polylog}{{\mathrm{polylog}}}
\allowdisplaybreaks
\usepackage{colortbl}
\definecolor{LightCyan}{rgb}{0.8, 0.9, 1}
\definecolor{LightGray}{gray}{0.9}

\def \alg {\mathtt{Alg}}

\usepackage{enumitem}
\usepackage{colortbl}
\definecolor{LightCyan}{rgb}{0.8, 0.9, 1}

\usepackage{xcolor}

\ifdefined\final
\usepackage[disable]{todonotes}
\else
\usepackage[textsize=tiny]{todonotes}
\fi
\usepackage[colorlinks,
            linkcolor=red,
            anchorcolor=blue,
            citecolor=blue
            ]{hyperref}

\newcommand{\aopt}{{\cA^{\text{opt}}}}
\newcommand{\asubopt}{{\cA^{\text{sub}}}}
\newcommand{\eventmiss}{{\cE_{\text{miss}}}}
\newcommand{\eventsubopt}{{\cE_{\text{sub}}}}

\newcommand{\class}[2]{{\Xi}_{#1, #2}}

\newcommand{\moss}{\textsf{MOSS}}
\newcommand{\compare}{\textsf{Compare}}

\makeatletter
\newcommand*{\rom}[1]{\expandafter\@slowromancap\romannumeral #1@}
\makeatother

\title{\huge Minimax Optimal Regret for Bandits with Multiple Optimal Arms}

\author{
    Kaixuan Ji\thanks{Department of Computer Science, University of California, Los Angeles, CA 90095, USA; e-mail: {\tt kaixuanji@cs.ucla.edu}} 
    ~~
    Qiwei Di\thanks{Department of Computer Science, University of California, Los Angeles, CA 90095, USA; e-mail: {\tt qiwei2000@cs.ucla.edu}}
    ~~
    Qingyue Zhao\thanks{Department of Computer Science, University of California, Los Angeles, CA 90095, USA; e-mail: {\tt zhaoqy24@cs.ucla.edu}}
    ~~
    Quanquan Gu\thanks{Department of Computer Science, University of California, Los Angeles, CA 90095, USA; e-mail: {\tt qgu@cs.ucla.edu}}
}
\date{}
\begin{document}
\maketitle

\begin{abstract}
We study multi-armed bandits with multiple optimal arms, a setting motivated by practical decision-making applications in which many candidates perform equally well. For $K$-armed bandits with $A$ optimal arms over horizon $T$, the minimax regret is known to be $\widetilde{\Theta}\Big(\frac{K-A}{\sqrt{KA}}\sqrt{T}\Big)$, but the gap between the existing upper and lower bounds can be as large as a $\log^{3/2} T \log^{1/2} K$ factor. In this paper, we close this gap. We first propose two novel algorithms, for the regimes $A \leq K/2$ and $A \geq K/2$ respectively, based on dyadic peeling of the horizon and the retention of a near-optimal arm across iterations. We show that they achieve regret $O\big(\sqrt{KT/A}\big)$ when $A \leq K/2$ and $O\Big(\frac{K-A}{K}\sqrt{T}\Big)$ when $A \geq K/2$. We further establish matching lower bounds for both regimes. Together, our upper and lower bounds settle the minimax regret of bandits with multiple optimal arms as $\Theta\Big(\frac{K-A}{\sqrt{KA}}\sqrt{T}\Big)$, up to constant factors.
\end{abstract}

\section{Introduction}

The multi-armed bandit (MAB) is a fundamental model of sequential decision-making~\citep{lai1985asymptotically,auer2002finite,lattimore2020bandit} with numerous practical applications~\citep{li2010contextual,bouneffouf2020survey}. In each of $T$ rounds, a learner chooses one of $K$ arms and observes a noisy reward of the chosen arm, with the goal of maximizing its cumulative reward. The performance of a learner is measured by its regret, the gap between its cumulative reward and that of always playing an optimal arm. For $K$-armed bandits, the minimax regret is well established to be $\Theta(\sqrt{KT})$~\citep{audibert2009minimax,lattimore2018refining}.

The worst-case rate $\Theta(\sqrt{KT})$, however, is attained by instances with a unique optimal arm, whereas in many applications the optimal decision is not unique. For instance, when selecting prompts or candidate solutions for large language models, many of them may perform equally well, e.g., all solutions that pass the test cases of a coding task~\citep{pryzant2023automatic,jimenez2024swe,jain2025livecodebench}. Intuitively, the presence of $A > 1$ optimal arms should make the problem easier, since a uniformly random arm is optimal with probability $A/K$. This intuition was exploited by sub-sampling algorithms~\citep{zhu2020regret,de2021bandits}, which run a minimax optimal algorithm on a random subset of $\Theta(K\log T/A)$ arms. Building on this idea, \citet{ji2026bandits} showed that the minimax regret is $\widetilde\Theta\big(\frac{K-A}{\sqrt{KA}}\sqrt{T}\big)$, i.e., optimal up to logarithmic factors. Nevertheless, their upper bounds carry an extra $\sqrt{\log T}$ factor when $A \leq K/2$ and an extra $\log^{3/2} T$ factor when $A \geq K/2$, while their lower bound for $A \geq K/2$ loses a $\sqrt{\log K}$ factor. 
This gap motivates the following question:
\begin{center}
    \emph{What is the minimax regret of bandits with multiple optimal arms?}
\end{center}

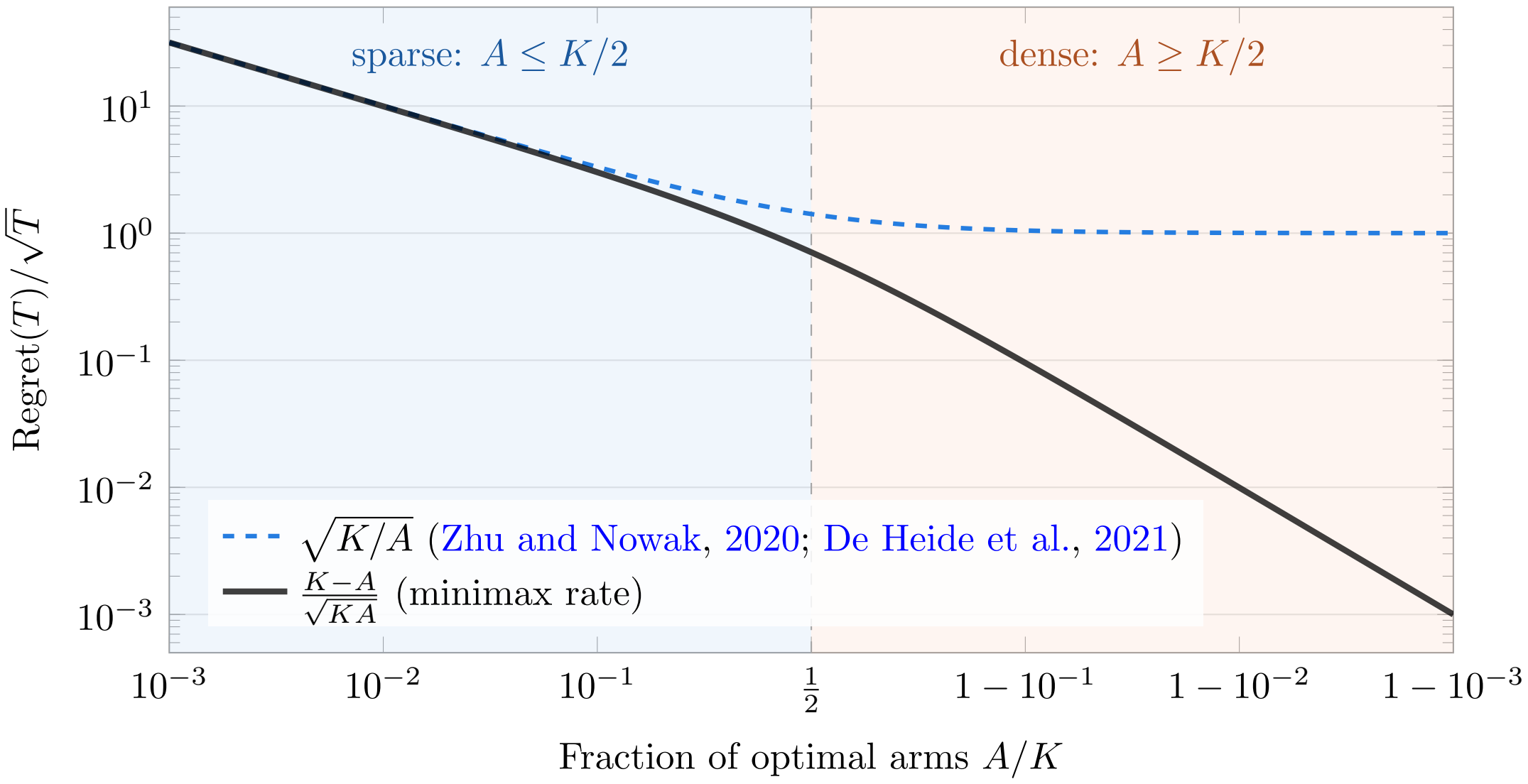
\begin{figure}[t]
\centering
\begin{tikzpicture}
\definecolor{sparsecol}{HTML}{257DE0}
\definecolor{densecol}{HTML}{F47230}
\begin{axis}[
    width=0.82\linewidth, height=0.46\linewidth,
    xmin=-3, xmax=3, ymin=5e-4, ymax=60,
    ymode=log,
    domain=-3:3, samples=241,
    xtick={-3,-2,-1,0,1,2,3},
    xticklabels={$10^{-3}$,$10^{-2}$,$10^{-1}$,$\frac{1}{2}$,$1-10^{-1}$,$1-10^{-2}$,$1-10^{-3}$},
    xlabel={Fraction of optimal arms $A/K$},
    ylabel={$\regret(T)/\sqrt{T}$},
    axis line style={gray!70}, tick style={gray!70},
    ymajorgrids, grid style={gray!20},
    tick label style={font=\small}, label style={font=\small},
    legend style={font=\small, draw=none, fill=white, fill opacity=0.85, text opacity=1, at={(0.03,0.04)}, anchor=south west},
    legend cell align=left,
    clip=true,
]
\fill[sparsecol, opacity=0.07] (axis cs:-3,5e-4) rectangle (axis cs:0,60);
\fill[densecol, opacity=0.07] (axis cs:0,5e-4) rectangle (axis cs:3,60);
\draw[gray!70, dashed] (axis cs:0,5e-4) -- (axis cs:0,60);
\node[font=\small, text=sparsecol!70!black, anchor=north] at (axis cs:-1.5,45) {sparse: $A \leq K/2$};
\node[font=\small, text=densecol!70!black, anchor=north] at (axis cs:1.5,45) {dense: $A \geq K/2$};
\addplot[sparsecol, dashed, line width=1.2pt] {sqrt(1+10^(-x))};
\addlegendentry{$\sqrt{K/A}$~\citep{zhu2020regret,de2021bandits}}
\addplot[black, line width=1.6pt, opacity=0.75] {(1/(1+10^(x)))*sqrt(1+10^(-x))};
\addlegendentry{$\frac{K-A}{\sqrt{KA}}$ (minimax rate)}
\end{axis}
\end{tikzpicture}
\caption{The minimax regret $\Theta\big(\frac{K-A}{\sqrt{KA}}\sqrt{T}\big)$ (solid), normalized by $\sqrt{T}$, as a function of the fraction of optimal arms $A/K$, with constant factors omitted. The horizontal axis is logarithmic in $A/K$ to the left of $1/2$ and in $1-A/K$ to the right of $1/2$. In the sparse regime $A \leq K/2$ (left), the rate behaves as $\sqrt{K/A}$ (dashed), whereas in the dense regime $A \geq K/2$ (right), it behaves as $(K-A)/K$ and falls far below $\sqrt{K/A}$.}
\label{fig:regret}
\end{figure}

In this paper, we answer this question by showing that the minimax regret is $\Theta\big(\frac{K-A}{\sqrt{KA}}\sqrt{T}\big)$ for all $1 \leq A \leq K-1$ and $T \geq K$ (see Figure~\ref{fig:regret}). We first propose two algorithms, for the regimes $A \leq K/2$ and $A \geq K/2$, respectively. Both algorithms peel the horizon into dyadic iterations; in each iteration, they run a minimax optimal algorithm on a fresh random sample of $\Theta(K/A)$ arms together with the arm retained from the previous iteration, and then retain a near-optimal arm for the next iteration. Since the retained arm carries information across iterations, each sample only needs to contain an optimal arm with constant probability. This removes the $\log T$ factor from the sample size of previous approaches, and with it the logarithmic factors in the upper bounds. We further establish lower bounds for both regimes that match the upper bounds up to constant factors, thereby settling the question. Our contributions are summarized as follows.

\begin{itemize}[leftmargin=*]
    \item For the sparse regime $A \leq K/2$, we propose an algorithm that combines dyadic peeling, a fresh random subset of $\Theta(K/A)$ arms in each iteration, and a single retained arm. We show that it achieves $O(\sqrt{KT/A})$ regret, which improves upon the best known upper bound~\citep{ji2026bandits} by a factor of $\sqrt{\log T}$.
    \item For the dense regime $A \geq K/2$, we propose an algorithm that compares the retained arm with a single random challenger in each iteration through a balanced two-arm comparison subroutine (Algorithm~\ref{alg:compare}). We show that it achieves $O\big(\frac{K-A}{K}\sqrt{T}\big)$ regret, which improves upon the best known upper bound~\citep{ji2026bandits} by a factor of $\log^{3/2} T$.
    \item We establish matching lower bounds of $\Omega(\sqrt{KT/A})$ for $A \leq K/2$ and $\Omega\big(\frac{K-A}{K}\sqrt{T}\big)$ for $A \geq K/2$, where the latter improves upon the lower bound of~\citet{ji2026bandits} by a factor of $\sqrt{\log K}$.
    Together with our upper bounds, this settles the minimax regret as $\Theta\Big(\frac{K-A}{\sqrt{KA}}\sqrt{T}\Big)$ up to constant factors.
\end{itemize}

\noindent\textbf{Notation.} The action set $\cA$ is assumed to be finite throughout the paper.
For nonnegative sequences $\{x_n\}$ and $\{y_n\}$, we write $x_n = O(y_n)$ if $\limsup_{n\to\infty}{x_n}/{y_n} < \infty$, $x_n = o(y_n)$ if $\lim_{n\to\infty}{x_n}/{y_n} = 0$, $y_n = \Omega(x_n)$ (interchangeably written as $y_n \gtrsim x_n$) if $x_n = O(y_n)$, and $y_n = \Theta(x_n)$ if $x_n = O(y_n)$ and $x_n = \Omega(y_n)$. We further employ $\tilde{O}(\cdot), \tilde{\Omega}(\cdot)$, and $\tilde{\Theta}(\cdot)$ to hide $\polylog$ factors. 
For a pair of probability measures $\PP \ll \QQ$ on the same space, we use $\mathrm{TV}(\PP, \QQ)$ to denote their total variation distance, and $\kl{\PP}{\QQ} \coloneqq \int \log({\ud \PP}/{\ud \QQ})\ud \PP$ to denote their KL divergence. 
We denote $[N] \coloneqq \{1, \ldots, N\}$ for any positive integer $N$. Boldfaced lowercase letters, such as $\xb$, are reserved for vectors, whose $i$-th entry is denoted by $x_i$. 

\section{Related Work}\label{sec:related}

\paragraph{Bandits with Multiple Optimal Arms.}
Multi-armed bandits with multiple optimal arms have been studied in both the pure exploration and the regret minimization settings. In the pure exploration setting, the existence of multiple correct answers can substantially reduce the sample complexity~\citep{de2021bandits,katz2020true}, and the asymptotically optimal instance-dependent sample complexity of fixed-confidence best arm identification has been established both when the number of optimal arms is unknown~\citep{degenne2019pure} and when it is known~\citep{truong2026optimal}. In the regret minimization setting, a line of work on bandits with a large or even infinite number of arms~\citep{wang2008algorithms,chaudhuri2017pac,chaudhuri2018quantile,aziz2018pure,bayati2020unreasonable,kalvit2020finite} exploits the abundance of good arms through sub-sampling. Specializing to $K$-armed bandits with $A$ optimal arms, \citet{zhu2020regret,de2021bandits} obtained an $\widetilde O(\sqrt{KT/A})$ regret, which is near-optimal when $K - A = \Omega(K)$. Most recently, \citet{ji2026bandits} sharpened the upper bound to $\widetilde O\Big(\frac{K-A}{\sqrt{KA}}\sqrt{T}\Big)$ and established matching lower bounds up to logarithmic factors for all $1 \leq A \leq K-1$. Our work closes the remaining logarithmic gap between these upper and lower bounds.

\paragraph{Minimax Regret of Bandits.}
For $K$-armed bandits, the minimax regret is known to be $\Theta(\sqrt{KT})$. On the upper bound side, this rate was first achieved by MOSS~\citep{audibert2009minimax}. This minimax optimal guarantee was later extended to hold simultaneously with asymptotically optimal instance-dependent guarantees~\citep{lattimore2018refining} and with finite-time instance-dependent guarantees~\citep{garivier2019explore}. Despite these advances, for bandits with $A$ optimal arms, the best known upper bounds still carry logarithmic factors in $T$~\citep{zhu2020regret,de2021bandits,ji2026bandits}.
On the lower bound side, minimax lower bounds for bandits are commonly derived from two-point or multiple-hypothesis testing arguments, such as Le Cam's and Assouad's methods~\citep{yu1997assouad,tsybakov2009introduction}. However, when coming to the scenarios of bandit with $A$ optimal arms, these additive arguments become ineffective when $K - A = o(K)$, in which case any two instances must share at least one optimal arm. To address this, \citet{ji2026bandits} adopted a multiplicative change-of-measure argument, which has also appeared in~\citet{degenne2019pure,garivier2021nonasymptotic,ji2026optimal}. In this paper, we adopt the same approach, which suffices to establish the desired lower bound.


\section{Problem Setup}\label{sec:setup}

We consider a $K$-armed multi-armed bandit (MAB) with $A$ optimal arms, denoted by a tuple $(\cA, r, T)$, where $K := |\cA| < \infty$ is the number of actions, $r: \cA \to [0, 1]$ is the reward function unknown to the learner, and $T \geq 1$ is the total number of interactions. At each round $t \in [T]$, the learner selects an action $a_t \in \cA$ according to some strategy, and observes a noisy reward $r_t = r(a_t) + \varepsilon_t$, where $\varepsilon_t$ is $1$-sub-Gaussian~\citep[Definition~5.2]{lattimore2020bandit}. The learner's goal is to minimize the regret:
\begin{align*}
    \regret(T) = \sum_{t=1}^T r^* - \sum_{t=1}^T \EE [r(a_t)],
\end{align*}
where $r^* = \max_{a \in \cA} r(a)$ and the expectation is taken with respect to the randomness of the algorithm and the noise. In this paper, we consider the case where the set of optimal arms $\aopt := \{a \in \cA: r(a) = \max_{a' \in \cA} r(a')\}$ has a known cardinality $1 \leq A \leq K-1$. We denote by $\asubopt := \cA \setminus \aopt$ the set of suboptimal arms. Our goal is to characterize the minimax regret over the instance class
\begin{align}
    \inf_{\alg}\sup_{ \nu \in \class{K}{A}} \regret_{\alg, \nu}(T), \label{eq:minimax-regret}
\end{align}
for given $K,A,T$, where $\class{K}{A}:=\{\nu: | \aopt(\nu) | = A\}$ and $\regret_{\alg,\nu}(T)$ denotes the regret of algorithm $\alg$ on instance $\nu$.

\section{Algorithm for Sparse Optimal Arms}\label{sec:sparse}

In this section, we present an algorithm for learning $K$-armed bandits with $A$ optimal arms, where $A \leq K/2$. We describe the algorithm in Section~\ref{sec:alg-design-sparse}, along with the theoretical guarantee in Section~\ref{sec:upper-sparse}.

\subsection{Algorithm Design}\label{sec:alg-design-sparse}

Our algorithm is summarized in Algorithm~\ref{alg:sparse}. Following MOSS++~\citep{zhu2020regret}, Algorithm~\ref{alg:sparse} peels the time horizon $[T]$ into $\lfloor \log_2 T \rfloor + 1$ dyadic iterations, where iteration $i$ consists of $T_i \approx 2^i$ rounds. In each iteration $i$, following the sub-sampling approach~\citep{zhu2020regret,de2021bandits,ji2026bandits}, the algorithm samples a subset $\cS_i \subseteq \cA$ of $\Theta(K/A)$ arms uniformly at random. It then runs a minimax optimal bandit algorithm, such as MOSS~\citep{audibert2009minimax}, on the candidate set $\cB_i = \cS_i \cup \{v_{i-1}\}$, where $v_{i-1}$ is the arm retained from the previous iteration. Finally, the algorithm draws $v_i \in \cB_i$ according to the empirical play frequencies within iteration $i$, and passes it to the next iteration as a proxy for the best arm in $\cB_i$.

\begin{algorithm}[t]
\caption{Epoch sampling with one retained arm}\label{alg:sparse}
\begin{algorithmic}[1]
\REQUIRE Action set $\cA$, time horizon $T$, number of optimal arms $A \leq K/2$.
\STATE Let $L = \min\{K, \lceil (K\log 4)/A \rceil\}$, $H = \lfloor \log_2 T \rfloor$, $T_i = 2^i$ for $i = 0, 1, \ldots, H-1$, and $T_H = T - 2^H + 1$.
\STATE Draw $v_0 \sim \Unif(\cA)$ and play it at round $1$.
\FOR{$i = 1, 2, \ldots, H$}
    \STATE Draw $\cS_i \subseteq \cA$ of $L$ arms uniformly at random, and let $\cB_i = \cS_i \cup \{v_{i-1}\}$.
    \STATE Run any minimax optimal bandit algorithm, such as MOSS~\citep{audibert2009minimax}, on $\cB_i$ for $T_i$ rounds.
    \STATE Let $s \sim \Unif([T_i])$, and let $v_i = a_{\tau_i+s}$, where $\tau_i = \sum_{j=0}^{i-1} T_j$.
\ENDFOR
\end{algorithmic}
\end{algorithm}

\subsection{Analysis and Discussion}\label{sec:upper-sparse}

We first provide the intuition behind the analysis of Algorithm~\ref{alg:sparse}. Recall that $r^* = \max_{a \in \cA} r(a)$, and let $\regret_{\moss}(T_i)$ denote the regret of the bandit algorithm in iteration $i$ relative to the best arm in $\cB_i$. Following~\citet{zhu2020regret}, the first step of the analysis is the following regret decomposition for sub-sampling algorithms:
\begin{align}
    \regret(T) \approx \sum_{i=1}^H T_i \cdot \EE\Big[r^* - \max_{a \in \cB_i} r(a)\Big] + \sum_{i=1}^H \EE\big[\regret_{\moss}(T_i)\big]. \label{eq:regret-decomp-sparse}
\end{align}
This decomposition splits the overall regret into two parts: the first term is the cost of sub-sampling, i.e., the gap between the best candidate and the optimal arms, and the second term is the cost of exploration within the candidate set. We first show that the dyadic peeling does not affect the second term. Recall that a minimax optimal algorithm incurs $O(\sqrt{KT})$ regret on a $K$-armed bandit. Since $|\cB_i| \leq L + 1 \leq 2L$, the regret in iteration $i$ is bounded by $O(\sqrt{2LT_i})$. Consequently, we have the overall upper bound
\begin{align*}
    \sum_{i=1}^H \EE\big[\regret_{\moss}(T_i)\big] \lesssim \sum_{i=1}^H \sqrt{2L T_i} \leq \sqrt{2L}\sum_{i=1}^H 2^{i/2} \lesssim \sqrt{LT},
\end{align*}
where the last inequality holds since $2^H \leq T$. Therefore, the key is to bound the first term. Let $\delta_i = r^* - \max_{a \in \cB_i} r(a)$ be the gap of the best candidate in iteration $i$. If $\cS_i \cap \aopt \neq \emptyset$, then $\max_{a \in \cB_i} r(a) = r^*$ and hence $\delta_i = 0$. Otherwise, since $v_{i-1} \in \cB_i$, we have $\delta_i \leq r^* - r(v_{i-1})$. Moreover, since $v_{i-1}$ is drawn according to the empirical play frequencies of iteration $i-1$, we have $\EE\big[r^* - r(v_{i-1})\big] = \EE[\delta_{i-1}] +\EE\big[\regret_{\moss}(T_{i-1})\big]/T_{i-1}$. Since $\cS_i$ is drawn independently of $v_{i-1}$, we obtain the recursion
\begin{align}
    \EE[\delta_i] \leq \PP\big[\cS_i \cap \aopt = \emptyset\big] \cdot \bigg(\EE[\delta_{i-1}] + \frac{\EE\big[\regret_{\moss}(T_{i-1})\big]}{T_{i-1}}\bigg) \lesssim \frac{1}{4} \bigg(\EE[\delta_{i-1}] + \sqrt{\frac{L}{T_{i-1}}} \bigg), \label{eq:recursion-sparse-optimal-arms}
\end{align}
where the second inequality holds since the choice $L = \Theta(K/A)$ ensures $\PP\big[\cS_i \cap \aopt = \emptyset\big] \leq 1/4$, and since the minimax guarantee gives $\EE[\regret_{\moss}(T_{i-1})]/T_{i-1} \lesssim \sqrt{L/T_{i-1}}$. Solving this recursion directly leads to $\EE[\delta_i] \lesssim \sqrt{L/T_i}$. Consequently, the first term in~\eqref{eq:regret-decomp-sparse} is bounded by $\sum_{i=1}^H T_i \sqrt{L/T_i} \lesssim \sqrt{LT}$. Finally, since $L = O(K/A)$, we obtain an $O(\sqrt{KT/A})$ regret without logarithmic factors. This intuition is formalized in the following theorem, whose proof is deferred to Appendix~\ref{app:proof-upper-sparse}.

\begin{theorem}\label{thm:upper-sparse}
Given any $K \geq 2$, $1 \leq A \leq K/2$, and $T \geq K$, on any $K$-armed bandit $\nu \in \class{K}{A}$, Algorithm~\ref{alg:sparse} admits the following regret guarantee:
\begin{align*}
    \regret(T) = O\bigg(\sqrt{\frac{KT}{A}}\bigg).
\end{align*}
\end{theorem}

Previously, \citet[Theorem~4.1]{ji2026bandits} obtained an $O\big(\sqrt{KT\log T/A}\big)$ regret for $A \leq K/2$ by running a minimax optimal algorithm on a single randomly selected subset of $L = \Theta((K/A)\log T)$ arms. Compared to their result, the $O\big(\sqrt{KT/A}\big)$ regret of Algorithm~\ref{alg:sparse} in Theorem~\ref{thm:upper-sparse} is strictly better by a factor of $\sqrt{\log T}$. We will show in Section~\ref{sec:lower} that this rate matches the lower bound up to constant factors.

\section{Algorithm for Dense Optimal Arms}\label{sec:dense}

In this section, we present an algorithm for learning $K$-armed bandits with $A$ optimal arms, where $A \geq K/2$. We describe the algorithm in Section~\ref{sec:alg-design-dense}, along with the theoretical guarantee in Section~\ref{sec:upper-dense}.


\subsection{Algorithm Design}\label{sec:alg-design-dense}

Our algorithm is summarized in Algorithm~\ref{alg:dense}. Algorithm~\ref{alg:dense} follows the same dyadic peeling of the time horizon $[T]$ as Algorithm~\ref{alg:sparse}, where iteration $i$ consists of $T_i \approx 2^i$ rounds. Similar to Algorithm~\ref{alg:sparse}, in each iteration $i$, the algorithm samples a challenger $c_i \in \cA$ uniformly at random and pairs it with the retained arm $v_{i-1}$ to form the candidate set $\cB_i = \{v_{i-1}, c_i\}$ of this iteration. Then, instead of running an arbitrary minimax optimal algorithm as the subroutine, Algorithm~\ref{alg:dense} invokes a specifically designed minimax optimal algorithm, \compare{} (Algorithm~\ref{alg:compare}), on $\cB_i$. Besides achieving the minimax regret on the candidate set, \compare{} additionally guarantees that the better arm in the candidate set is pulled $\Omega(T)$ times in expectation. Formally, the properties of \compare{} are summarized in the following lemma.

\begin{lemma}\label{lem:compare}
Given any two arms $u, w \in \cA$ and any horizon $T \in \{2, 4, 8, \ldots\}$, let $a_1, \ldots, a_T$ be the arms played by $\compare(u, w, T)$ (Algorithm~\ref{alg:compare}), and let $N_a(T) = \sum_{t=1}^T \ind\{a_t = a\}$. Then \compare{} is minimax optimal, that is,
\begin{align*}
    \EE\bigg[\sum_{t=1}^T \Big(\max_{a \in \{u, w\}} r(a) - r(a_t)\Big)\bigg] = O(\sqrt{T}).
\end{align*}
In addition to the minimax guarantee, if $r(u) \neq r(w)$, then the number of pulls of the suboptimal arm $a_{\mathrm{subopt}} = \argmin_{a \in \{u, w\}} r(a)$ satisfies $\EE\big[N_{a_{\mathrm{subopt}}}(T)\big] \leq 3T/5$.
\end{lemma}


After running the \compare{} subroutine, as in Algorithm~\ref{alg:sparse}, the algorithm draws $v_i \in \cB_i$ according to the empirical play frequencies within iteration $i$, and passes it to the next iteration.

\begin{algorithm}[t]
\caption{Epoch sampling with one retained arm and one challenger}\label{alg:dense}
\begin{algorithmic}[1]
\REQUIRE Action set $\cA$, time horizon $T$.
\STATE Let $H = \lfloor \log_2 T \rfloor$, $T_i = 2^i$ for $i = 0, 1, \ldots, H-1$, and $T_H = T - 2^H + 1$.
\STATE Draw $v_0 \sim \Unif(\cA)$ and play it at round $1$.
\FOR{$i = 1, 2, \ldots, H$}
    \STATE Draw a challenger $c_i \sim \Unif(\cA)$, and let $\cB_i = \{v_{i-1}, c_i\}$.
    \STATE Run $\compare(v_{i-1}, c_i, 2^i)$ (Algorithm~\ref{alg:compare}), and stop it after $T_i$ rounds.
    \STATE Let $s \sim \Unif([T_i])$, and let $v_i = a_{\tau_i+s}$, where $\tau_i = \sum_{j=0}^{i-1} T_j$.
\ENDFOR
\end{algorithmic}
\end{algorithm}

\begin{algorithm}[t]
\caption{$\compare$: balanced two-arm comparison}\label{alg:compare}
\begin{algorithmic}[1]
\REQUIRE Two arms $u, w \in \cA$, horizon $T \in \{2, 4, 8, \ldots\}$.
\IF{$u = w$}
    \STATE Play $u$ for all $T$ rounds, and terminate.
\ENDIF
\FOR{$s = 1, 2, 4, \ldots, T/2$}
    \STATE Pull $u$ and $w$ alternately until each of them has been pulled $s$ times in this invocation.
    \STATE Let $\widehat r_s(a) = s^{-1}\sum_{t=1}^{2s} r_t \ind\{a_t = a\}$ for $a \in \{u, w\}$, where $a_t$ and $r_t$ are the arm played and the reward observed at the $t$-th round of this invocation.
    \STATE Let $\widehat \Delta_s = \widehat r_s(u) - \widehat r_s(w)$ and $\Gamma(s) = \sqrt{16\log(T/s)/s}$.
    \IF{$|\widehat \Delta_s| > \Gamma(s)$}
        \STATE Play $\argmax_{a \in \{u, w\}} \widehat r_s(a)$ for all the remaining rounds, and terminate.
    \ENDIF
\ENDFOR
\end{algorithmic}
\end{algorithm}

\subsection{Analysis and Discussion}\label{sec:upper-dense}

We first provide the intuition behind the analysis of Algorithm~\ref{alg:dense}. Following~\citet{ji2026bandits}, the key observation in this regime is that a random sample of $O(1)$ arms from $\cA$ contains at least one suboptimal arm with probability only $O((K-A)/K)$, which leads to the additional $(K-A)/K$ factor in their upper bound. This observation also applies to Algorithm~\ref{alg:dense}, since the candidate set $\cB_i$ is likewise constructed by sampling from $\cA$. To see this, we start from the same regret decomposition as~\eqref{eq:regret-decomp-sparse}, with the subroutine \moss{} replaced by \compare{}:
\begin{align}
    \regret(T) \approx \sum_{i=1}^H T_i \cdot \EE\Big[r^* - \max_{a \in \cB_i} r(a)\Big] + \sum_{i=1}^H \EE\big[\regret_{\compare}(T_i)\big], \label{eq:regret-decomp-dense}
\end{align}
where $\regret_{\compare}(T_i)$ denotes the regret of \compare{} in iteration $i$ relative to the best arm in $\cB_i$. We will show that, in the dense regime, both terms on the right-hand side of~\eqref{eq:regret-decomp-dense} carry an additional factor $(K-A)/K$.

We start with the first term. Recall that $\delta_i = r^* - \max_{a \in \cB_i} r(a)$. Following the derivation of~\eqref{eq:recursion-sparse-optimal-arms}, with the subset $\cS_i$ replaced by the single challenger $c_i$, we obtain
\begin{align*}
    \EE[\delta_i] \leq \PP\big[c_i \in \asubopt\big] \cdot \bigg(\EE[\delta_{i-1}] + \frac{\EE\big[\regret_{\compare}(T_{i-1})\big]}{T_{i-1}}\bigg).
\end{align*}
Since $\PP[c_i \in \asubopt] = (K-A)/K \leq 1/2$, and $\EE[\regret_{\compare}(T_{i-1})] \lesssim \sqrt{T_{i-1}}$ by Lemma~\ref{lem:compare}, we obtain the recursion
\begin{align*}
    \EE[\delta_i] \leq \frac{K-A}{K} \bigg(\EE[\delta_{i-1}] + \frac{\EE\big[\regret_{\compare}(T_{i-1})\big]}{T_{i-1}}\bigg) \lesssim \frac{1}{2}\EE[\delta_{i-1}] + \frac{K-A}{K} \cdot \frac{1}{\sqrt{T_{i-1}}}.
\end{align*}
As in Section~\ref{sec:upper-sparse}, solving this recursion directly yields $\EE[\delta_i] \lesssim (K-A)K^{-1}/\sqrt{T_i}$. Consequently, the first term in~\eqref{eq:regret-decomp-dense} is bounded by $\sum_{i=1}^H T_i \cdot (K-A)K^{-1}/\sqrt{T_i} \lesssim (K-A)K^{-1}\sqrt{T}$.

Now we turn to the second term in~\eqref{eq:regret-decomp-dense}. Following~\citet{ji2026bandits}, we obtain the factor $(K-A)/K$ in the second term by bounding the probability that $\cB_i$ contains at least one suboptimal arm, since \compare{} incurs no regret otherwise. Let $\eventsubopt(i) = \{\cB_i \cap \asubopt \neq \emptyset\}$ be the event that $\cB_i$ contains at least one suboptimal arm, and let $\eventmiss(i) = \{\cB_i \subseteq \asubopt\}$ be the event that both arms in $\cB_i$ are suboptimal. Our goal is to show that $\PP[\eventsubopt(i)] = O((K-A)/K)$ for all $i$. To this end, we first derive a recursion for $\PP[\eventsubopt(i)]$. In iteration $i+1$, the set $\cB_{i+1}$ contains a suboptimal arm only if either the retained arm $v_i$ or the new challenger $c_{i+1}$ is suboptimal. Therefore, a union bound yields
\begin{align}
    \PP\big[\eventsubopt(i+1)\big] \leq \PP\big[c_{i+1} \in \asubopt\big] + \PP\big[v_i \in \asubopt\big] = \frac{K-A}{K} + \PP\big[v_i \in \asubopt\big]. \label{eq:dense-event-subopt-decomp}
\end{align}
For the second term, the retained arm $v_i$ is suboptimal only if either both arms in $\cB_i$ are suboptimal, or $\cB_i$ consists of one optimal and one suboptimal arm and $v_i$ is drawn as the suboptimal one. By Lemma~\ref{lem:compare}, since $v_i$ is drawn according to the empirical play frequencies, the latter happens with probability at most $3/5$ on $\eventsubopt(i) \setminus \eventmiss(i)$. Therefore,
\begin{align*}
    \PP\big[v_i \in \asubopt\big] &\leq \PP\big[\eventmiss(i)\big] + \frac{3}{5}\Big(\PP\big[\eventsubopt(i)\big] - \PP\big[\eventmiss(i)\big]\Big).
\end{align*}
It remains to bound $\PP[\eventmiss(i)]$. Since $c_i$ is drawn independently of $v_{i-1}$, and $v_{i-1} \in \asubopt$ implies $\eventsubopt(i)$, we have $\PP[\eventmiss(i)] = (K-A)K^{-1} \cdot \PP[v_{i-1} \in \asubopt] \leq (K-A)K^{-1} \cdot \PP[\eventsubopt(i)]$. Plugging this into the inequality above and using $A \geq K/2$ immediately leads to
\begin{align}
    \PP\big[v_i \in \asubopt\big] & \leq \bigg(\frac{3}{5} + \frac{2(K-A)}{5K}\bigg) \PP\big[\eventsubopt(i)\big] \leq \frac{4}{5}\PP\big[\eventsubopt(i)\big]. \label{eq:upper-bound-suboptimal-survived}
\end{align}
Combining~\eqref{eq:upper-bound-suboptimal-survived} with~\eqref{eq:dense-event-subopt-decomp}, we obtain the recursion
\begin{align*}
    \PP\big[\eventsubopt(i+1)\big] \leq \frac{K-A}{K} + \frac{4}{5}\PP\big[\eventsubopt(i)\big],
\end{align*}
which, together with $\PP[\eventsubopt(1)] \leq 2(K-A)/K$, immediately gives $\PP[\eventsubopt(i)] \leq 5(K-A)/K$ for every $i \in [H]$. Since $\regret_{\compare}(T_i) = 0$ outside $\eventsubopt(i)$, Lemma~\ref{lem:compare} yields $\EE[\regret_{\compare}(T_i)] \lesssim \PP[\eventsubopt(i)] \sqrt{2^i} \lesssim (K-A)K^{-1}\sqrt{2^i}$, and hence the second term in~\eqref{eq:regret-decomp-dense} is also bounded by $O((K-A)K^{-1}\sqrt{T})$. This intuition is formalized in the following theorem, whose proof is deferred to Appendix~\ref{app:proof-upper-dense}.

\begin{theorem}\label{thm:upper-dense}
Given any $K \geq 2$, $K/2 \leq A \leq K-1$, and $T \geq 1$, on any $K$-armed bandit $\nu \in \class{K}{A}$, Algorithm~\ref{alg:dense} admits the following regret guarantee
\begin{align*}
    \regret(T) = O\bigg(\frac{K-A}{K}\sqrt{T}\bigg).
\end{align*}
\end{theorem}

Previously, for $A \geq K/2$, \citet[Theorem~4.1]{ji2026bandits} obtained an $O\big((K-A)K^{-1}\sqrt{T}\log^{3/2} T\big)$ regret upper bound\footnote{\citet{ji2026bandits} additionally cap the subset size by $L \leq K-A+1$, so that the exact logarithmic factor in their bound is $\min\{\log T, K-A+1\}^{3/2}$, which equals $\Theta(\log^{3/2} T)$ whenever $K - A \gtrsim \log T$.}. Compared to their result, the $O\big((K-A)K^{-1}\sqrt{T}\big)$ regret of Algorithm~\ref{alg:dense} in Theorem~\ref{thm:upper-dense} is strictly better by a factor of $\log^{3/2} T$. We will show in Section~\ref{sec:lower} that this rate matches the lower bound up to constant factors.

\section{Lower Bounds}\label{sec:lower}

In this section, we provide lower bounds for learning $K$-armed bandits with $A$ optimal arms. We begin with the regime in which the number of optimal arms is small relative to $K$. This lower bound was first suggested by~\citet{zhu2020regret}, and the version we present is a direct generalization of \citet[Theorem~5.1]{ji2026bandits}\footnote{\citet[Theorem~5.1]{ji2026bandits} only claim the rate for $A \leq K/4$, but their proof directly generalizes to $A \leq K/2$. We present the generalized theorem and its proof for completeness.}. Its proof is provided in Appendix~\ref{app:proof-lower-sparse}.

\begin{theorem}[Lower bound for $A \leq K/2$]\label{thm:lower-sparse}
Given any $K \geq 2$, $1 \leq A \leq K/2$, and $T \geq (K-A)/A$, for any algorithm $\alg$, there exists a $K$-armed bandit $\nu \in \class{K}{A}$ on which the algorithm suffers $\Omega\big(\sqrt{KT/A}\big)$ regret.
\end{theorem}

We next consider the regime in which $A$ is comparable to $K$. We present the following lower bound for this regime, whose proof is provided in Appendix~\ref{app:proof-lower-dense}.

\begin{theorem}[Lower bound for $A \geq K/2$]\label{thm:lower-dense}
Given any $K \geq 2$, $K/2 \leq A \leq K-1$, and $T \geq 1$, for any algorithm $\alg$, there exists a $K$-armed bandit $\nu \in \class{K}{A}$ on which the algorithm suffers $\Omega\big((K-A)K^{-1}\sqrt{T}\big)$ regret.
\end{theorem}

\begin{remark}\label{rmk:lower-dense-improvement}
For $A \geq K/2$, an $\Omega\big((K-A)K^{-1}\sqrt{T/\log K}\big)$ lower bound was previously established in~\citet[Theorem~5.2]{ji2026bandits} for $T \geq 4/\log K$. In contrast, Theorem~\ref{thm:lower-dense} establishes an $\Omega\big((K-A)K^{-1}\sqrt{T}\big)$ lower bound for all $T \geq 1$, which improves upon the previous result by a factor of $\sqrt{\log K}$ and removes the logarithmic factor entirely.
\end{remark}

Theorem~\ref{thm:lower-sparse} shows that, when $A \leq K/2$, the regret of any algorithm is lower bounded by $\Omega\big(\sqrt{KT/A}\big)$. On the other hand, when $A \geq K/2$, Theorem~\ref{thm:lower-dense} shows that the regret of any algorithm is lower bounded by $\Omega\big((K-A)K^{-1}\sqrt{T}\big)$. Together with the upper bounds characterized in Theorems~\ref{thm:upper-sparse} and~\ref{thm:upper-dense}, these lower bounds show that Algorithms~\ref{alg:sparse} and~\ref{alg:dense} are minimax optimal up to constant factors in the sparse and dense regimes, respectively. Altogether, these results settle the minimax regret~\eqref{eq:minimax-regret} as
\begin{align*}
    \inf_{\alg}\sup_{\nu \in \class{K}{A}} \regret_{\alg, \nu}(T) = \Theta\bigg(\frac{K-A}{\sqrt{KA}}\sqrt{T}\bigg)
\end{align*}
for all $K \geq 2$, $1 \leq A \leq K-1$, and $T \geq K$.

\section{Conclusion}\label{sec:conclusion}

In this paper, we studied the minimax regret of stochastic $K$-armed bandits with exactly $A$ optimal arms. We first proposed two sub-sampling algorithms that peel the time horizon into dyadic iterations and retain a single arm across iterations according to the empirical play frequencies, achieving $O(\sqrt{KT/A})$ regret for $A \leq K/2$ and $O((K-A)K^{-1}\sqrt{T})$ regret for $A \geq K/2$, respectively. We further established matching $\Omega(\sqrt{KT/A})$ and $\Omega((K-A)K^{-1}\sqrt{T})$ lower bounds for the two regimes. Together, these results settle the minimax regret of bandits with multiple optimal arms as $\Theta\Big(\frac{K-A}{\sqrt{KA}} \sqrt{T}\Big)$. Future directions include extending this constant-factor characterization to settings where the number of optimal arms is unknown, as well as to structured bandit problems such as linear and contextual bandits with multiple optimal actions.

\subsection*{Acknowledgment}

The proof ideas are partially developed by GPT-6 Astra under the authors’ guidance. The authors re-organized the proof, verified the proof
details, prepared the draft, and take full responsibility for the contents.

\appendix

\section{Proof of Theorem~\ref{thm:upper-sparse}}\label{app:proof-upper-sparse}

Throughout the proof, we require the bandit algorithm invoked in each iteration of Algorithm~\ref{alg:sparse} to be minimax optimal in the following sense: there exists a universal constant $C_0$ such that, for any $\ell$ arms with mean rewards in $[0,1]$ and $1$-sub-Gaussian noise and any horizon $T \geq 1$, its expected regret over $T$ rounds relative to the best of the $\ell$ arms is at most $C_0\sqrt{\ell T}$; without loss of generality, we assume $C_0 \geq 1$. By Corollary~\ref{cor:moss-all-budget}, \moss{} satisfies this requirement with $C_0 = 40$.

\begin{proof}[Proof of Theorem~\ref{thm:upper-sparse}]
Fix an instance $\nu \in \class{K}{A}$ and recall that $r^* = \max_{a \in \cA} r(a)$. For every arm $a \in \cA$, let $\Delta(a) := r^* - r(a) \in [0,1]$ denote its gap, so that $\regret(T) = \sum_{t=1}^T \EE[\Delta(a_t)]$.

We start from the regret decomposition~\eqref{eq:regret-decomp-sparse}. Recall from Algorithm~\ref{alg:sparse} that $\tau_i = \sum_{j=0}^{i-1} T_j$. Since $T_j = 2^j$ for $j \leq H-1$, we have $\tau_i = 2^i - 1$ for every $i \in [H]$, and $\tau_H + T_H = T$. Hence round $1$ is the round on which $v_0$ is played, and, for $i \in [H]$, iteration $i$ consists of the rounds $\tau_i + 1, \ldots, \tau_i + T_i$; together, these rounds partition $[T]$. For every round $t$ in iteration $i \in [H]$, we split the gap of the played arm as
\begin{align*}
    \Delta(a_t) = \Big(r^* - \max_{a \in \cB_i} r(a)\Big) + \Big(\max_{a \in \cB_i} r(a) - r(a_t)\Big),
\end{align*}
where the first term is the gap $\delta_i = r^* - \max_{a \in \cB_i} r(a)$ between the best candidate in $\cB_i$ and the global optimum, and the second term is nonnegative since $a_t \in \cB_i$. Summing the second term over the rounds of iteration $i$ gives the regret of the bandit algorithm in iteration $i$ relative to the best arm in $\cB_i$, that is, $\regret_{\moss}(T_i) = \sum_{t = \tau_i + 1}^{\tau_i + T_i} \big(\max_{a \in \cB_i} r(a) - r(a_t)\big)$. Summing over all rounds and taking expectations, we obtain the exact form of~\eqref{eq:regret-decomp-sparse},
\begin{align}
    \regret(T) = \EE[\Delta(v_0)] + \sum_{i=1}^H T_i \cdot \EE\Big[r^* - \max_{a \in \cB_i} r(a)\Big] + \sum_{i=1}^H \EE\big[\regret_{\moss}(T_i)\big]. \label{eq:proof-sparse-decomp}
\end{align}
For the first term, since $\Delta(v_0) \in [0,1]$, we have
\begin{align}
    \EE[\Delta(v_0)] \leq 1. \label{eq:proof-sparse-zero}
\end{align}

We next tackle the third term, which is the regret of running the minimax optimal algorithm in each iteration. Fix $i \in [H]$ and condition on the history before iteration $i$ together with $\cS_i$, which determines $\cB_i$. Conditionally, iteration $i$ runs a fresh invocation of the bandit algorithm on the fixed candidate set $\cB_i$ with horizon $T_i$, and the rewards it observes are fresh draws from the reward distributions of the arms in $\cB_i$. Since $|\cB_i| \leq |\cS_i| + 1 = L + 1$, the minimax guarantee gives $\EE[\regret_{\moss}(T_i) \mid \cB_i] \leq C_0\sqrt{|\cB_i| T_i} \leq C_0\sqrt{(L+1)T_i}$, and hence, taking expectations,
\begin{align}
    \EE\big[\regret_{\moss}(T_i)\big] \leq C_0\sqrt{(L+1)T_i}, \qquad i \in [H]. \label{eq:proof-sparse-within}
\end{align}
The dyadic peeling does not affect the overall rate: since $T_i \leq 2^i$ for every $i \in [H]$ and $2^H \leq T$, the per-iteration bounds form a geometric series dominated by its last term,
\begin{align*}
    \sum_{i=1}^H \sqrt{T_i} \leq \sum_{i=1}^H 2^{i/2} \leq \frac{\sqrt{2}}{\sqrt{2} - 1}\, 2^{H/2} = (2 + \sqrt{2})\, 2^{H/2} \leq (2 + \sqrt{2})\sqrt{T}.
\end{align*}
Summing~\eqref{eq:proof-sparse-within} over $i \in [H]$, we obtain
\begin{align}
    \sum_{i=1}^H \EE\big[\regret_{\moss}(T_i)\big] \leq (2 + \sqrt{2})\, C_0\sqrt{(L+1)T}. \label{eq:proof-sparse-second}
\end{align}

We then consider the second term on the right-hand side of~\eqref{eq:proof-sparse-decomp}. Fix $i \in [H]$. If $\cS_i \cap \aopt \neq \emptyset$, then $\cB_i$ contains an optimal arm, so that $\delta_i = 0$. Otherwise, since $v_{i-1} \in \cB_i$, we have $\delta_i \leq r^* - r(v_{i-1}) = \Delta(v_{i-1})$. Therefore,
\begin{align*}
    \delta_i \leq \Delta(v_{i-1}) \cdot \ind\big\{\cS_i \cap \aopt = \emptyset\big\}.
\end{align*}
Since $\cS_i$ is drawn independently of the history before iteration $i$, and in particular of $v_{i-1}$, taking expectations gives
\begin{align}
    \EE[\delta_i] \leq \PP\big[\cS_i \cap \aopt = \emptyset\big] \cdot \EE[\Delta(v_{i-1})]. \label{eq:proof-sparse-retain}
\end{align}
For $i \geq 2$, the retained arm $v_{i-1} = a_{\tau_{i-1} + s}$ is drawn with $s \sim \Unif([T_{i-1}])$ independently of the trajectory of iteration $i-1$. Applying Lemma~\ref{lem:random-recommendation} to iteration $i-1$ and splitting $\Delta(a_t)$ as above, we obtain
\begin{align*}
    \EE[\Delta(v_{i-1})] = \frac{1}{T_{i-1}}\EE\bigg[\sum_{t = \tau_{i-1}+1}^{\tau_{i-1} + T_{i-1}} \Delta(a_t)\bigg] = \EE[\delta_{i-1}] + \frac{\EE\big[\regret_{\moss}(T_{i-1})\big]}{T_{i-1}}.
\end{align*}
Plugging this identity into~\eqref{eq:proof-sparse-retain}, we obtain, for $i = 2, \ldots, H$,
\begin{align*}
    \EE[\delta_i] & \leq \PP\big[\cS_i \cap \aopt = \emptyset\big] \bigg(\EE[\delta_{i-1}] + \frac{\EE\big[\regret_{\moss}(T_{i-1})\big]}{T_{i-1}}\bigg)  \\
    & \leq \PP\big[\cS_i \cap \aopt = \emptyset\big] \bigg(\EE[\delta_{i-1}] + C_0\sqrt{\frac{L+1}{T_{i-1}}}\bigg),
\end{align*}
where the second inequality holds due to the guarantee~\eqref{eq:proof-sparse-within} of the minimax optimal algorithm. It remains to bound $\PP\big[\cS_i \cap \aopt = \emptyset\big]$. If $L = K$, then $\cS_i = \cA$ contains every optimal arm, and this probability is zero. Otherwise, $L = \lceil (K\log 4)/A \rceil$, and since $\cS_i$ is a uniformly random subset of $L$ arms, among which $K - A$ are suboptimal,
\begin{align}
    \PP\big[\cS_i \cap \aopt = \emptyset\big] = \frac{\binom{K-A}{L}}{\binom{K}{L}} = \prod_{j=0}^{L-1} \frac{K - A - j}{K - j} \leq \bigg(1 - \frac{A}{K}\bigg)^L \leq \exp\bigg(-\frac{AL}{K}\bigg) \leq \exp(-\log 4) = \frac{1}{4}, \label{eq:proof-sparse-miss}
\end{align}
where the binomial coefficient in the numerator is zero if $L > K - A$, the first inequality holds since $(K-A-j)/(K-j) \leq (K-A)/K$ for every $0 \leq j < K - A$, the second inequality holds since $1 - x \leq e^{-x}$, and the last inequality holds since $L \geq (K\log 4)/A$. Let $\cB_0 := \{v_0\}$, so that $\delta_0 = r^* - r(v_0) = \Delta(v_0)$. Substituting~\eqref{eq:proof-sparse-miss} into the recursion above and into~\eqref{eq:proof-sparse-retain} with $i = 1$, we obtain the exact contraction
\begin{align}
    \EE[\delta_1] \leq \frac{1}{4}\EE[\delta_0], \qquad \EE[\delta_i] \leq \frac{1}{4} \bigg(\EE[\delta_{i-1}] + C_0\sqrt{\frac{L+1}{T_{i-1}}}\bigg), \quad i = 2, \ldots, H. \label{eq:proof-sparse-contraction}
\end{align}

Now we solve this contraction using Lemma~\ref{lem:epoch-contraction}. For $i = 2, \ldots, H$, we have $T_{i-1} = 2^{i-1}$, so that $C_0\sqrt{(L+1)/T_{i-1}} = \sqrt{2}\,C_0\sqrt{L+1}/\sqrt{2^i}$. Hence~\eqref{eq:proof-sparse-contraction} implies
\begin{align*}
    \EE[\delta_i] \leq \frac{1}{4}\,\EE[\delta_{i-1}] + \frac{\beta}{\sqrt{2^i}}, \qquad i \in [H], \qquad \text{where } \beta := \frac{\sqrt{2}}{4}\,C_0\sqrt{L+1},
\end{align*}
which, for $i = 1$, holds since $\beta \geq 0$. Applying Lemma~\ref{lem:epoch-contraction} to the sequence $\EE[\delta_0], \EE[\delta_1], \ldots, \EE[\delta_H]$ with $\rho = 1/4$, we obtain $\sum_{i=0}^H 2^i\,\EE[\delta_i] \leq (2 + \sqrt{2})\,D\,2^{H/2}$, where $D = \max\{\EE[\delta_0], \beta/(1 - \sqrt{2}/4)\}$. Since $\EE[\delta_0] = \EE[\Delta(v_0)] \leq 1 \leq C_0\sqrt{L+1}$ by~\eqref{eq:proof-sparse-zero} and $\beta/(1 - \sqrt{2}/4) = \sqrt{2}\,C_0\sqrt{L+1}/(4 - \sqrt{2}) \leq C_0\sqrt{L+1}$, we have $D \leq C_0\sqrt{L+1}$. Finally, using $T_i \leq 2^i$ for every $i \in [H]$ and $2^H \leq T$, we obtain
\begin{align}
    \sum_{i=1}^H T_i \cdot \EE[\delta_i] \leq \sum_{i=0}^H 2^i\,\EE[\delta_i] \leq (2 + \sqrt{2})\, C_0\sqrt{(L+1)T}. \label{eq:proof-sparse-first}
\end{align}

Combining~\eqref{eq:proof-sparse-decomp},~\eqref{eq:proof-sparse-zero},~\eqref{eq:proof-sparse-second}, and~\eqref{eq:proof-sparse-first}, we obtain
\begin{align*}
    \regret(T) \leq 1 + 2(2 + \sqrt{2})\, C_0\sqrt{(L+1)T}.
\end{align*}
It remains to bound $L + 1$. Since $A \leq K/2$, we have $K/A \geq 2$, and hence $L + 1 \leq (K\log 4)/A + 2 \leq (\log 4 + 1)K/A \leq 3K/A$. Since $1 \leq C_0\sqrt{KT/A}$ and $1 + 2(2 + \sqrt{2})\sqrt{3} < 13$, we conclude that
\begin{align*}
    \regret(T) \leq 13\, C_0\sqrt{\frac{KT}{A}} = O\bigg(\sqrt{\frac{KT}{A}}\bigg),
\end{align*}
which finishes the proof.
\end{proof}

\section{Proofs for Section~\ref{sec:dense}}\label{app:dense}

\subsection{Proof of Lemma~\ref{lem:compare}}\label{app:proof-compare}


\begin{proof}[Proof of Lemma~\ref{lem:compare}]

If $r(u) = r(w)$, which includes the case $u = w$, then the regret is zero and the second property is vacuous. Hence, we only need to consider the case $r(u) \neq r(w)$. Without loss of generality, we assume that $r(u) > r(w)$, so that $w = a_{\mathrm{subopt}}$, and let $\Delta := r(u) - r(w) \in (0,1]$. Let $\cD_T := \{1, 2, 4, \ldots, T/2\}$ denote the set of checks. Recall that $\widehat \Delta_s$ is the difference between the empirical means of $u$ and $w$ after $s$ pulls of each arm. Since the reward noise is $1$-sub-Gaussian, the Chernoff bound gives, for every $x \geq 0$,
\begin{align}
    \PP\big[\widehat \Delta_s - \Delta \leq -x\big]
    \leq \exp\bigg(-\frac{sx^2}{4}\bigg).
    \label{eq:proof-compare-conc}
\end{align}
Let $s^* := \min\big(\big\{s \in \cD_T : \Gamma(s) < \Delta/2\big\} \cup \{T/2\} \big)$ denote the first check at which the confidence width is smaller than half of the gap, or $T/2$, whichever is smaller. We will show that, with high probability, \compare{} commits to $u$ no later than the check at $s^*$. To this end, consider the event $\cE :=\bigcap_{s \in \cD_T, \ s \leq s^*} \big\{\widehat \Delta_s \geq \Delta - \Gamma(s)\big\}$. On the event $\cE$, for every $s \in \cD_T$ with $s \leq s^*$, we have
\begin{align*}
    \widehat \Delta_s \geq \Delta - \Gamma(s) > -\Gamma(s).
\end{align*}
Therefore, \compare{} cannot commit to $w$ at any check up to and including $s^*$. Moreover, if $s^* < T/2$, then by the definition of $s^*$,
\begin{align*}
    \widehat \Delta_{s^*} \geq \Delta - \Gamma(s^*) > \Gamma(s^*).
\end{align*}
Consequently, \compare{} commits to $u$ no later than the check at $s^*$. If $s^* = T/2$, then either \compare{} commits to $u$ at an earlier check or both arms are pulled exactly $T/2$ times. Therefore, on $\cE$, the number of pulls of $w$ always satisfies $N_w(T) \leq s^*$.

We next show that $\cE$ holds with high probability. By~\eqref{eq:proof-compare-conc} and a union bound,
\begin{align}
    \PP[\cE^c] \leq \sum_{\substack{s \in \cD_T \\ s \leq s^*}}
    \exp\bigg(-\frac{s\,\Gamma(s)^2}{4}\bigg) 
    = \sum_{\substack{s \in \cD_T \\ s \leq s^*}} \bigg(\frac{s}{T}\bigg)^4
    \leq \bigg(\frac{s^*}{T}\bigg)^4 \sum_{k=0}^\infty 2^{-4k}
    = \frac{16}{15}\bigg(\frac{s^*}{T}\bigg)^4,
    \label{eq:proof-compare-good}
\end{align}
where the equality holds since $s\,\Gamma(s)^2 = 16\log(T/s)$, and the last inequality follows from the dyadic structure of $\cD_T$.

Both guarantees of \compare{} now follow. First, for the number of pulls of $w$, we have
\begin{align}
    \EE[N_w(T)] \leq s^* + T\PP[\cE^c] \leq s^* + \frac{16}{15}T\bigg(\frac{s^*}{T}\bigg)^4 \leq \frac{T}{2} + \frac{T}{15} \leq \frac{3T}{5},
    \label{eq:proof-compare-pulls}
\end{align}
where the first inequality holds since $N_w(T) \leq s^*$ on $\cE$ and $N_w(T) \leq T$ on $\cE^c$, the second inequality holds due to~\eqref{eq:proof-compare-good}, and the third inequality holds due to $s^* \leq T/2$. This finishes the proof of the second property. For the regret guarantee, let $\regret_{\compare}(T)$ denote the regret of \compare{} relative to $u$, which equals $\Delta N_w(T)$. Then
\begin{align}
    \EE\big[\regret_{\compare}(T)\big] = \Delta\,\EE[N_w(T)] \leq \Delta \bigg(s^* + \frac{16}{15}T\bigg(\frac{s^*}{T}\bigg)^4\bigg) = \Delta s^* \bigg(1 + \frac{16}{15}\bigg(\frac{s^*}{T}\bigg)^3\bigg) \leq \frac{17}{15}\Delta s^*, \label{eq:proof-compare-regret}
\end{align}
where the last inequality holds due to $s^* \leq T/2$. It remains to bound $s^*$ in terms of the gap $\Delta$. If $T\Delta^2 \leq 1$, then $\Delta \leq 1/\sqrt{T}$, and~\eqref{eq:proof-compare-regret} together with $s^* \leq T/2$ gives
\begin{align*}
    \EE\big[\regret_{\compare}(T)\big] \leq \frac{17}{15}\cdot\frac{T}{2}\cdot\frac{1}{\sqrt{T}} \leq \sqrt{T}.
\end{align*}
Now suppose $T\Delta^2 > 1$, and let $\bar s$ be the smallest power of two such that $\bar s \geq 64(1 + \log(T\Delta^2))/\Delta^2$. Since $64(1 + \log(T\Delta^2))/\Delta^2 \geq 1$, we have $\bar s < 128(1 + \log(T\Delta^2))/\Delta^2$. We claim that $s^* \leq \bar s$. Indeed, if $\bar s \geq T/2$, then the claim follows from $s^* \leq T/2$. Otherwise, $\bar s \in \cD_T$, and since $\bar s \geq 1/\Delta^2$, we have $T/\bar s \leq T\Delta^2$, so that
\begin{align*}
    \Gamma(\bar s)^2 = \frac{16\log(T/\bar s)}{\bar s} \leq \frac{16\log(T\Delta^2)}{\bar s} < \frac{16(1 + \log(T\Delta^2))}{\bar s} \leq \frac{\Delta^2}{4}.
\end{align*}
Hence $\Gamma(\bar s) < \Delta/2$, and $s^* \leq \bar s$ by the definition of $s^*$. Plugging $s^* \leq \bar s < 128(1 + \log(T\Delta^2))/\Delta^2$ into~\eqref{eq:proof-compare-regret}, we obtain
\begin{align*}
    \EE\big[\regret_{\compare}(T)\big] \leq \frac{17}{15}\cdot\frac{128(1 + \log(T\Delta^2))}{\Delta} = \frac{2176}{15}\sqrt{T}\cdot\frac{1 + \log(T\Delta^2)}{\sqrt{T\Delta^2}} \leq \frac{2176}{15}\cdot\frac{2}{\sqrt{e}}\sqrt{T},
\end{align*}
where the equality holds since $1/\Delta = \sqrt{T}/\sqrt{T\Delta^2}$, and the second inequality holds since $T\Delta^2 > 1$ and the function $y \mapsto (1 + \log y)/\sqrt{y}$ is maximized over $y \geq 1$ at $y = e$, with maximum value $2/\sqrt{e}$. Combining both cases, we obtain $\EE[\regret_{\compare}(T)] = O(\sqrt{T})$, which proves the first property and finishes the proof.

\end{proof}

\subsection{Proof of Theorem~\ref{thm:upper-dense}}\label{app:proof-upper-dense}

Throughout the proof, let $C_1$ be a universal constant such that the first property in Lemma~\ref{lem:compare} holds with $O(\sqrt{T})$ replaced by $C_1\sqrt{T}$; without loss of generality, we assume $C_1 \geq 1$.

\begin{proof}[Proof of Theorem~\ref{thm:upper-dense}]
Fix an instance $\nu \in \class{K}{A}$ and recall that $r^* = \max_{a \in \cA} r(a)$. For every arm $a \in \cA$, let $\Delta(a) := r^* - r(a) \in [0,1]$ denote its gap, so that $\regret(T) = \sum_{t=1}^T \EE[\Delta(a_t)]$. Note that $(K-A)/K$ is the probability that a uniformly random arm is suboptimal, and $(K-A)/K \leq 1/2$ since $A \geq K/2$.

We start from the regret decomposition~\eqref{eq:regret-decomp-dense}. As in the proof of Theorem~\ref{thm:upper-sparse}, $\tau_i = \sum_{j=0}^{i-1} T_j = 2^i - 1$ for every $i \in [H]$, and $\tau_H + T_H = T$. Hence round $1$ is the round on which $v_0$ is played, and, for $i \in [H]$, iteration $i$ consists of the rounds $\tau_i + 1, \ldots, \tau_i + T_i$; together, these rounds partition $[T]$. For every round $t$ in iteration $i \in [H]$, we split the gap of the played arm as
\begin{align*}
    \Delta(a_t) = \Big(r^* - \max_{a \in \cB_i} r(a)\Big) + \Big(\max_{a \in \cB_i} r(a) - r(a_t)\Big),
\end{align*}
where the first term is the gap $\delta_i = r^* - \max_{a \in \cB_i} r(a)$ between the best candidate in $\cB_i$ and the global optimum, and the second term is nonnegative since $a_t \in \cB_i$. Summing the second term over the rounds of iteration $i$ gives the regret of \compare{} in iteration $i$ relative to the best arm in $\cB_i$, that is, $\regret_{\compare}(T_i) = \sum_{t = \tau_i + 1}^{\tau_i + T_i} \big(\max_{a \in \cB_i} r(a) - r(a_t)\big)$. Summing over all rounds and taking expectations, we obtain the exact form of~\eqref{eq:regret-decomp-dense},
\begin{align}
    \regret(T) = \EE[\Delta(v_0)] + \sum_{i=1}^H T_i \cdot \EE\Big[r^* - \max_{a \in \cB_i} r(a)\Big] + \sum_{i=1}^H \EE\big[\regret_{\compare}(T_i)\big]. \label{eq:proof-dense-decomp}
\end{align}
For the first term, since $\Delta(v_0) \leq \ind\{v_0 \in \asubopt\}$ and $v_0 \sim \Unif(\cA)$, we have
\begin{align}
    \EE[\Delta(v_0)] \leq \PP\big[v_0 \in \asubopt\big] = \frac{K-A}{K}. \label{eq:proof-dense-zero}
\end{align}

We then consider the second term on the right-hand side of~\eqref{eq:proof-dense-decomp}. Fix $i \in [H]$. If $c_i \in \aopt$, then $\cB_i$ contains an optimal arm, so that $\delta_i = 0$. Otherwise, since $v_{i-1} \in \cB_i$, we have $\delta_i \leq r^* - r(v_{i-1}) = \Delta(v_{i-1})$. Therefore,
\begin{align*}
    \delta_i \leq \Delta(v_{i-1}) \cdot \ind\big\{c_i \in \asubopt\big\}.
\end{align*}
Since $c_i$ is drawn independently of the history before iteration $i$, and in particular of $v_{i-1}$, taking expectations gives
\begin{align}
    \EE[\delta_i] \leq \PP\big[c_i \in \asubopt\big] \cdot \EE[\Delta(v_{i-1})]. \label{eq:proof-dense-retain}
\end{align}
For $i \geq 2$, the retained arm $v_{i-1} = a_{\tau_{i-1} + s}$ is drawn with $s \sim \Unif([T_{i-1}])$ independently of the trajectory of iteration $i-1$. Applying Lemma~\ref{lem:random-recommendation} to iteration $i-1$ and splitting $\Delta(a_t)$ as above, we obtain
\begin{align*}
    \EE[\Delta(v_{i-1})] = \frac{1}{T_{i-1}}\EE\bigg[\sum_{t = \tau_{i-1}+1}^{\tau_{i-1} + T_{i-1}} \Delta(a_t)\bigg] = \EE[\delta_{i-1}] + \frac{\EE\big[\regret_{\compare}(T_{i-1})\big]}{T_{i-1}}.
\end{align*}
Plugging this identity into~\eqref{eq:proof-dense-retain}, we obtain, for $i = 2, \ldots, H$,
\begin{align}
    \EE[\delta_i] \leq \PP\big[c_i \in \asubopt\big] \bigg(\EE[\delta_{i-1}] + \frac{\EE\big[\regret_{\compare}(T_{i-1})\big]}{T_{i-1}}\bigg). \label{eq:proof-dense-recursion-raw}
\end{align}
We now replace the two quantities in~\eqref{eq:proof-dense-recursion-raw} with their actual value and bound, respectively. First, since $c_i \sim \Unif(\cA)$, we have $\PP[c_i \in \asubopt] = (K-A)/K$. Second, fix $j \in [H]$ and condition on the history before iteration $j$ together with $c_j$, which determines $\cB_j$. Conditionally, iteration $j$ runs a fresh invocation of $\compare(v_{j-1}, c_j, 2^j)$ on the fixed arms $v_{j-1}, c_j$, stopped after $T_j \leq 2^j$ rounds, and the rewards it observes are fresh draws from the reward distributions of these arms. Since every summand of $\regret_{\compare}(T_j)$ is nonnegative, stopping \compare{} after $T_j \leq 2^j$ rounds does not increase its regret, and the first property in Lemma~\ref{lem:compare} gives
\begin{align}
    \EE\big[\regret_{\compare}(T_j) \mid \cB_j\big] \leq C_1\sqrt{2^j}, \qquad j \in [H]. \label{eq:proof-dense-within}
\end{align}
For $i = 2, \ldots, H$, applying~\eqref{eq:proof-dense-within} with $j = i - 1$ and $T_{i-1} = 2^{i-1}$ gives $\EE[\regret_{\compare}(T_{i-1})]/T_{i-1} \leq C_1/\sqrt{T_{i-1}}$. Let $\cB_0 := \{v_0\}$, so that $\delta_0 = r^* - r(v_0) = \Delta(v_0)$. Substituting these into~\eqref{eq:proof-dense-recursion-raw}, and into~\eqref{eq:proof-dense-retain} with $i = 1$, we obtain the exact contraction
\begin{align}
    \EE[\delta_1] \leq \frac{K-A}{K}\,\EE[\delta_0], \qquad \EE[\delta_i] \leq \frac{K-A}{K} \bigg(\EE[\delta_{i-1}] + \frac{C_1}{\sqrt{T_{i-1}}}\bigg), \quad i = 2, \ldots, H. \label{eq:proof-dense-contraction}
\end{align}
We solve this contraction using Lemma~\ref{lem:epoch-contraction}. For $i = 2, \ldots, H$, we have $T_{i-1} = 2^{i-1}$, so that $C_1/\sqrt{T_{i-1}} = \sqrt{2}\,C_1/\sqrt{2^i}$. Hence, using $(K-A)/K \leq 1/2$,~\eqref{eq:proof-dense-contraction} implies
\begin{align*}
    \EE[\delta_i] \leq \frac{1}{2}\,\EE[\delta_{i-1}] + \frac{\beta}{\sqrt{2^i}}, \qquad i \in [H], \qquad \text{where } \beta := \sqrt{2}\,C_1\frac{K-A}{K},
\end{align*}
which, for $i = 1$, holds since $\beta \geq 0$. Applying Lemma~\ref{lem:epoch-contraction} to the sequence $\EE[\delta_0], \EE[\delta_1], \ldots, \EE[\delta_H]$ with $\rho = 1/2$, we obtain $\sum_{i=0}^H 2^i\,\EE[\delta_i] \leq (2 + \sqrt{2})\,D\,2^{H/2}$, where $D = \max\{\EE[\delta_0], \beta/(1 - 1/\sqrt{2})\}$. Since $\EE[\delta_0] = \EE[\Delta(v_0)] \leq (K-A)/K$ by~\eqref{eq:proof-dense-zero} and $\beta/(1 - 1/\sqrt{2}) = 2(\sqrt{2} + 1)\,C_1 (K-A)/K \geq (K-A)/K$, we have $D \leq 2(\sqrt{2} + 1)\,C_1 (K-A)/K$. Finally, using $T_i \leq 2^i$ for every $i \in [H]$ and $2^H \leq T$, we obtain
\begin{align}
    \sum_{i=1}^H T_i \cdot \EE[\delta_i] \leq \sum_{i=0}^H 2^i\,\EE[\delta_i] \leq 2(2 + \sqrt{2})(\sqrt{2} + 1)\, C_1 \frac{K-A}{K}\sqrt{T}. \label{eq:proof-dense-first}
\end{align}

We now turn to the third term, which is the regret of running \compare{} in each iteration. To obtain the factor $(K-A)/K$ in this term, we bound the probability that $\cB_i$ contains at least one suboptimal arm, since \compare{} incurs no regret otherwise. Recall that, for $i \in [H]$, $\eventsubopt(i) = \{\cB_i \cap \asubopt \neq \emptyset\}$ is the event that $\cB_i$ contains at least one suboptimal arm, and $\eventmiss(i) = \{\cB_i \subseteq \asubopt\}$ is the event that both arms in $\cB_i$ are suboptimal. We first derive a recursion for $\PP[\eventsubopt(i)]$. Since $\cB_{i+1} = \{v_i, c_{i+1}\}$, a union bound gives, for $i = 0, 1, \ldots, H-1$,
\begin{align}
    \PP\big[\eventsubopt(i+1)\big] \leq \PP\big[c_{i+1} \in \asubopt\big] + \PP\big[v_i \in \asubopt\big] = \frac{K-A}{K} + \PP\big[v_i \in \asubopt\big]. \label{eq:proof-dense-union}
\end{align}
To bound $\PP[v_i \in \asubopt]$, fix $i \in [H-1]$, so that iteration $i$ runs \compare{} for its full horizon $T_i = 2^i$. Since $v_i = a_{\tau_i + s}$ with $s \sim \Unif([T_i])$ drawn independently of the trajectory of iteration $i$, conditioned on $\cB_i$, the probability that $v_i \in \asubopt$ equals the expected fraction of rounds in iteration $i$ on which a suboptimal arm is played. This probability equals $1$ on $\eventmiss(i)$ and $0$ on $\eventsubopt(i)^\complement$. On $\eventsubopt(i) \setminus \eventmiss(i)$, the set $\cB_i$ consists of one optimal and one suboptimal arm, which have unequal means, and the suboptimal arm is the inferior one; hence this probability is at most $3/5$ by the second property in Lemma~\ref{lem:compare}. Therefore,
\begin{align*}
    \PP\big[v_i \in \asubopt\big] \leq \PP\big[\eventmiss(i)\big] + \frac{3}{5}\Big(\PP\big[\eventsubopt(i)\big] - \PP\big[\eventmiss(i)\big]\Big) = \frac{3}{5}\PP\big[\eventsubopt(i)\big] + \frac{2}{5}\PP\big[\eventmiss(i)\big].
\end{align*}
Plugging this inequality into~\eqref{eq:proof-dense-union}, we obtain, for $i \in [H-1]$,
\begin{align}
    \PP\big[\eventsubopt(i+1)\big] \leq \frac{K-A}{K} + \frac{3}{5}\PP\big[\eventsubopt(i)\big] + \frac{2}{5}\PP\big[\eventmiss(i)\big]. \label{eq:proof-dense-sub-recursion-raw}
\end{align}

It remains to bound $\PP[\eventmiss(i)]$. Fix $i \in [H]$. Since $c_i \sim \Unif(\cA)$ is drawn independently of the history before iteration $i$, and in particular of $v_{i-1}$, and since $\{v_{i-1} \in \asubopt\} \subseteq \eventsubopt(i)$, we have
\begin{align*}
    \PP\big[\eventmiss(i)\big] = \PP\big[c_i \in \asubopt\big] \cdot \PP\big[v_{i-1} \in \asubopt\big] \leq \frac{K-A}{K} \cdot \PP\big[\eventsubopt(i)\big].
\end{align*}
Plugging this inequality into~\eqref{eq:proof-dense-sub-recursion-raw} and using $(K-A)/K \leq 1/2$, we obtain the exact recursion
\begin{align}
    \PP\big[\eventsubopt(i+1)\big] \leq \frac{K-A}{K} + \bigg(\frac{3}{5} + \frac{2(K-A)}{5K}\bigg)\PP\big[\eventsubopt(i)\big] \leq \frac{K-A}{K} + \frac{4}{5}\PP\big[\eventsubopt(i)\big], \qquad i \in [H-1]. \label{eq:proof-dense-sub-recursion}
\end{align}
We solve this recursion by induction on $i$. Since $v_0 \sim \Unif(\cA)$,~\eqref{eq:proof-dense-union} with $i = 0$ gives $\PP[\eventsubopt(1)] \leq 2(K-A)/K \leq 5(K-A)/K$. If $\PP[\eventsubopt(i)] \leq 5(K-A)/K$ for some $i \in [H-1]$, then~\eqref{eq:proof-dense-sub-recursion} gives $\PP[\eventsubopt(i+1)] \leq (K-A)/K + 4(K-A)/K = 5(K-A)/K$. Therefore,
\begin{align}
    \PP\big[\eventsubopt(i)\big] \leq 5\,\frac{K-A}{K}, \qquad i \in [H]. \label{eq:proof-dense-sub}
\end{align}

Now we apply~\eqref{eq:proof-dense-sub} to the third term on the right-hand side of~\eqref{eq:proof-dense-decomp}. Fix $i \in [H]$. On the event $\eventsubopt(i)^\complement$, both arms in $\cB_i$ are optimal, so that every arm played in iteration $i$ is optimal and $\regret_{\compare}(T_i) = 0$. Otherwise,~\eqref{eq:proof-dense-within} gives $\EE[\regret_{\compare}(T_i) \mid \cB_i] \leq C_1\sqrt{2^i}$. Therefore, by~\eqref{eq:proof-dense-sub},
\begin{align*}
    \EE\big[\regret_{\compare}(T_i)\big] \leq C_1\sqrt{2^i} \cdot \PP\big[\eventsubopt(i)\big] \leq 5C_1\frac{K-A}{K}\sqrt{2^i}, \qquad i \in [H].
\end{align*}
Since $\sum_{i=1}^H 2^{i/2} \leq (2 + \sqrt{2})\,2^{H/2} \leq (2 + \sqrt{2})\sqrt{T}$, as in the proof of Theorem~\ref{thm:upper-sparse}, summing the inequality above over $i \in [H]$ yields
\begin{align}
    \sum_{i=1}^H \EE\big[\regret_{\compare}(T_i)\big] \leq 5(2 + \sqrt{2})\, C_1 \frac{K-A}{K}\sqrt{T}. \label{eq:proof-dense-second}
\end{align}

Combining~\eqref{eq:proof-dense-decomp},~\eqref{eq:proof-dense-zero},~\eqref{eq:proof-dense-first}, and~\eqref{eq:proof-dense-second}, and using $C_1\sqrt{T} \geq 1$, we obtain
\begin{align*}
    \regret(T) \leq \Big(1 + 2(2 + \sqrt{2})(\sqrt{2} + 1) + 5(2 + \sqrt{2})\Big)\, C_1 \frac{K-A}{K}\sqrt{T} = (19 + 11\sqrt{2})\, C_1 \frac{K-A}{K}\sqrt{T}.
\end{align*}
Since $19 + 11\sqrt{2} < 35$, we conclude that
\begin{align*}
    \regret(T) \leq 35\, C_1\frac{K-A}{K}\sqrt{T} = O\bigg(\frac{K-A}{K}\sqrt{T}\bigg),
\end{align*}
which finishes the proof.
\end{proof}

\section{Proofs for Section~\ref{sec:lower}}\label{app:lower}

\subsection{Proof of Theorem~\ref{thm:lower-sparse}}\label{app:proof-lower-sparse}

\begin{proof}[Proof of Theorem~\ref{thm:lower-sparse}]
The hard instance construction largely follows Theorem~15.2 of~\citet{lattimore2020bandit}, and a similar idea was also presented in~\citet{de2021bandits}. Let $N_a(T) := \sum_{t=1}^T \ind\{a_t = a\}$, and define $N_{\cS}(T) := \sum_{a \in \cS} N_{a}(T)$ for a subset $\cS \subseteq \cA$.
Fix an arbitrary subset $\cS_0 \subseteq \cA$ such that $|\cS_0| = A$. For a parameter $\Delta \in (0,1/4]$ to be specified later, define the first bandit instance $\nu_0$ with reward distributions $\cN(r_0(a), 1)$, where
\begin{align*}
r_0(a) := \begin{cases}
\Delta, & a \in \cS_0,\\
0, & a \in \cS_0^\complement.
\end{cases}
\end{align*}
Thus, $\nu_0$ has exactly $A$ optimal arms, namely the arms in $\cS_0$. Let $\PP_0$ and $\EE_0$ denote probability and expectation under $\nu_0$ and $\alg$. Since $A \leq K/2$, we have $|\cS_0^\complement| = K - A \geq A$. Since $\sum_{a \in \cS_0^\complement} \EE_0[N_{a}(T)] \leq T$, letting $\cS_1$ consist of the $A$ arms in $\cS_0^\complement$ with the smallest $\EE_0[N_a(T)]$ gives $\cS_1 \subseteq \cS_0^\complement$, $|\cS_1| = A$, and
\begin{align}
\EE_0[N_{\cS_1}(T)] \leq \frac{A}{K-A}\sum_{a \in \cS_0^\complement}\EE_0[N_a(T)] \leq \frac{AT}{K-A}. \label{eq:least-sampled-subset}
\end{align}
We now define a second bandit instance $\nu_1$ with reward distributions $\cN(r_1(a), 1)$, where
\begin{align*}
r_1(a) := \begin{cases}
2\Delta, & a \in \cS_1,\\
\Delta, & a \in \cS_0,\\
0, & a \in (\cS_0 \cup \cS_1)^\complement.
\end{cases}
\end{align*}
Since $\Delta \leq 1/4$, all means lie in $[0,1]$. The instance $\nu_1$ also has exactly $A$ optimal arms, namely the arms in $\cS_1$. Similarly, we use $\PP_1$ and $\EE_1$ to denote probability and expectation under $\nu_1$ and $\alg$, and let $\regret_i(T)$ denote the expected regret under $\nu_i$. Now we consider the event $\cE := \big\{N_{\cS_1}(T) \geq T/2\big\}$. Under $\nu_0$, every arm in $\cS_1$ is suboptimal with gap $\Delta$. Consequently,
\begin{align*}
\regret_0(T) &\geq \Delta \EE_0[N_{\cS_1}(T)] \geq \frac{\Delta T}{2}\PP_0[\cE].
\end{align*}
Under $\nu_1$, every arm outside $\cS_1$ has suboptimality gap at least $\Delta$. Therefore,
\begin{align*}
\regret_1(T) \geq \Delta \EE_1[T-N_{\cS_1}(T)] \geq \frac{\Delta T}{2}\PP_1 \big[\cE^\complement \big].
\end{align*}
Combining the preceding two inequalities gives
\begin{align}
\regret_0(T)+\regret_1(T) \geq \frac{\Delta T}{2}\bigl(\PP_0[\cE]+\PP_1[\cE^\complement]\bigr).
\label{eq:regret-testing-reduction}
\end{align}

It remains to bound the right-hand side of~\eqref{eq:regret-testing-reduction}. First, by Lemma~\ref{lem:bretagnolle-huber},
\begin{align*}
\PP_0[\cE]+\PP_1[\cE^\complement] \geq \frac{1}{2}\exp\big(-\KL(\PP_0\|\PP_1)\big).
\end{align*}
The two instances differ only on the arms in $\cS_1$. For every $a \in \cS_1$, the reward distribution is $\cN(0,1)$ under $\nu_0$ and $\cN(2\Delta,1)$ under $\nu_1$. Using the divergence decomposition for bandits (see, e.g., \citealt[Lemma~15.1]{lattimore2020bandit}),
\begin{align*}
\KL(\PP_0 \| \PP_1) = \sum_{a \in \cS_1}\EE_0[N_{a}(T)]\KL\bigl(\cN(0,1) \|\cN(2\Delta,1)\bigr) = 2\Delta^2\EE_0[N_{\cS_1}(T)] \leq \frac{2\Delta^2AT}{K-A},
\end{align*}
where the last inequality follows from \eqref{eq:least-sampled-subset}. Now we choose
\begin{align*}
\Delta = \frac{1}{4}\sqrt{\frac{K-A}{AT}},
\end{align*}
which satisfies $\Delta \leq 1/4$ since $T \geq (K-A)/A$, and gives $\KL(\PP_0 \|\PP_1) \leq \frac{1}{8}$. As a result, $\PP_0[\cE]+\PP_1[\cE^\complement] \geq \exp(-1/8)/2$. Substituting this inequality into \eqref{eq:regret-testing-reduction} gives
\begin{align*}
\max\big\{\regret_0(T), \regret_1(T)\big\} \geq \frac{e^{-1/8}}{8}\Delta T = \frac{e^{-1/8}}{32}\sqrt{\frac{(K-A)T}{A}} \geq \frac{e^{-1/8}}{32\sqrt{2}}\sqrt{\frac{KT}{A}},
\end{align*}
where the last inequality holds since $A \leq K/2$ implies $K - A \geq K/2$. This proves Theorem~\ref{thm:lower-sparse}.
\end{proof}

\subsection{Proof of Theorem~\ref{thm:lower-dense}}\label{app:proof-lower-dense}

Before proving Theorem~\ref{thm:lower-dense}, we first specify the filtration induced jointly by the algorithm and the environment, and then compute the log-likelihood ratio between the trajectory distributions induced by two Gaussian bandit instances. Fix a bandit algorithm and consider bandit instances with mean vectors in $\RR^K$ and standard Gaussian reward noise. Define the filtration
\begin{align*}
    &\cF_0:=\{\emptyset,\Omega\}, \qquad \cF_t:=\sigma(a_1,r_1,\ldots,a_t,r_t), \qquad t\in[T],\\
    &\cG_{t+1} := \sigma(\cF_t,a_{t+1}), \qquad t=0,\ldots,T-1.
\end{align*}
Here $\cF_t$ contains the history up to round $t$, and $\cG_t$ further includes the action at round $t$. Then, under an instance $\lambda$ with mean vector $\blambda$, we have $r_t \mid \cG_t \sim \cN(\lambda_{a_t},1)$. For an instance $\lambda$, let $\PP_{\lambda}$ denote the trajectory distribution induced by the algorithm under $\lambda$. For every stopping time $\tau\leq T$ with respect to $(\cF_t)_{t=0}^T$, define the stopped trajectory distribution $\PP_{\lambda}^{\tau} := \PP_{\lambda}|_{\cF_\tau}$.

\begin{lemma}[Proposition~B.3, \citealt{ji2026bandits}]\label{lem:gaussian-llr}
For any two bandit instances $\lambda$ and $\mu$ with mean vectors $\blambda,\bmu \in\RR^K$ and any stopping time $\tau\leq T$, the log-likelihood ratio between the two stopped trajectory distributions satisfies
\begin{align}
    L_{\lambda,\mu}(\tau) := \log \frac{\ud\PP_{\lambda}^{\tau}}{\ud\PP_{\mu}^{\tau}} = \sum_{t=1}^{\tau} \bigg[(\lambda_{a_t}-\mu_{a_t}) (r_t-\lambda_{a_t}) + \frac{1}{2}(\lambda_{a_t}-\mu_{a_t})^2 \bigg].
    \label{eq:gaussian-llr}
\end{align}
\end{lemma}

We are now ready to prove Theorem~\ref{thm:lower-dense}.

\begin{proof}[Proof of Theorem~\ref{thm:lower-dense}]
The hard instance construction is inspired by Exercise~15.2 of~\citet{lattimore2020bandit} and follows \citet[Theorem~5.2]{ji2026bandits}. We consider the multi-armed bandit class parameterized by mean vectors:
\begin{align*}
\mu \in \cV_A:= \bigg\{ \bmu \in \bigg\{\frac{1}{2} , \frac{1}{2} -\Delta\bigg\}^K \bigg| \sum_{i=1}^K \ind\{\mu_i = 1/2\} = A \bigg\},
\end{align*}
where $\Delta \in (0, 1/2]$ is a parameter to be determined later. We further consider an auxiliary instance $\theta$ such that $\btheta = (1/2, \ldots, 1/2)^\top \in \RR^K$, and let $\cV = \cV_A \cup \{\theta\}$. Throughout the proof, the noise of rewards is standard Gaussian. For any $\mu \in \cV$, the corresponding instance is $([K], r_{\mu}, T)$ with reward function $r_{\mu}(i) = \mu_i$. Every instance indexed by $\cV_A$ belongs to $\class{K}{A}$, while $\theta$ is only auxiliary.
For any $\mu \in \cV_A$, we use $\aopt(\mu)$ to denote the set of optimal arms (those with mean reward $1/2$) and $\asubopt(\mu)$ to denote the set of suboptimal arms. Our goal is to show that, for any algorithm $\alg$, there exists $\mu \in \cV_A$ such that
\begin{align*}
    \regret_{\alg, \mu}(T) =\Omega\bigg(\frac{K-A}{K}\sqrt{T}\bigg).
\end{align*}
In the subsequent proof, we drop the subscript $\alg$ when there is no ambiguity, and use $\PP_\mu, \EE_\mu$ to denote the probability and expectation over trajectories induced by $\alg$ and instance $\mu$.

Now we consider any $\mu \in \cV_A$ and its difference from $\theta$, in terms of the distribution of induced trajectories. Consider the random variable $X_{\mu} = \sum_{a \in \asubopt(\mu)} N_{a}(T)$, where $N_a(T) = \sum_{t=1}^T \ind\{a_t = a\}$. Then
\begin{align*}
    \regret_{\mu}(T) = \Delta\,\EE_{\mu}[X_{\mu}].
\end{align*}
On the other hand, since $0 \leq X_{\mu} \leq T$, Lemma~\ref{lem:change-of-measure} implies that, for any $\gamma > 0$,
\begin{align}
    \EE_{\mu}[X_{\mu}] \geq e^{-\gamma} \bigg[ \EE_{\theta}[X_{\mu}] - T \PP_{\theta}\bigg(\log \frac{\ud\PP_{\theta}}{\ud\PP_{\mu}}  > \gamma \bigg)\bigg]. \label{eq:lower-bound-change-of-measure}
\end{align}
To lower bound the right-hand side, we need to properly choose the threshold $\gamma$, which requires computing $\log (\ud\PP_{\theta} / \ud\PP_{\mu})$. Applying Lemma~\ref{lem:gaussian-llr} with $\lambda = \theta$ and $\tau=T$ gives
\begin{align*}
    \log \frac{\ud\PP_{\theta}}{\ud\PP_{\mu}} &= \sum_{t=1}^T
    \bigg[ (\theta_{a_t}-\mu_{a_t})(r_t-\theta_{a_t}) + \frac{1}{2}
        (\theta_{a_t}-\mu_{a_t})^2 \bigg] \\
    & = \underbrace{\frac{1}{2}\sum_{a \in \asubopt(\mu)} N_{a}(T)(\theta_a - \mu_a)^2}_{I_1} + \underbrace{\sum_{t=1}^T \bigg(r_t-\frac12\bigg) \Delta\ind\{a_t \in \asubopt(\mu)\}}_{I_2}.
\end{align*}
Since $\sum_{a \in \asubopt(\mu)} N_{a}(T) \leq T$, we have $I_1 \leq T\Delta^2/2$. For the second term, consider
\begin{align*}
    M_t = \sum_{s=1}^t \xi_s, \quad \text{where } \xi_s = \bigg(r_s - \frac12 \bigg) \Delta\ind\{\cE_s(\mu)\} \text{ and } \cE_s(\mu) = \{a_s \in \asubopt(\mu)\},
\end{align*}
so that $I_2 = M_T$. Recall the filtrations $(\cF_t)$ and $(\cG_t)$ defined above. Under $\PP_\theta$, every arm has mean $1/2$ and standard Gaussian noise, and hence
\begin{align}
    \EE_{\theta}\bigg[r_t - \frac12 \bigg| \cG_t\bigg] = 0, \qquad \EE_{\theta}\bigg[\bigg(r_t - \frac12\bigg)^2 \bigg| \cG_t\bigg] = 1. \label{eq:cond-moments}
\end{align}
Since $\ind\{\cE_t(\mu)\}$ is $\cG_t$-measurable, \eqref{eq:cond-moments} gives $\EE_\theta[\xi_t | \cG_t] = 0$ and $\EE_\theta[\xi_t^2 | \cG_t] = \Delta^2\ind\{\cE_t(\mu)\}$. Since $\cF_{t-1} \subseteq \cG_t$, the tower property yields $\EE_\theta[\xi_t | \cF_{t-1}] = 0$, i.e., $(M_t)_{t=0}^T$ is a martingale under $\PP_\theta$. Consequently, for any $s < t$, $\xi_s$ is $\cF_{t-1}$-measurable and $\EE_\theta[\xi_s\xi_t] = \EE_\theta\big[\xi_s\EE_\theta[\xi_t | \cF_{t-1}]\big] = 0$. Therefore, all cross terms vanish and
\begin{align}
    \EE_\theta[I_2^2] = \EE_\theta[M_T^2] = \sum_{t=1}^T \EE_\theta[\xi_t^2] = \Delta^2\sum_{t=1}^T\EE_\theta\big[\ind\{\cE_t(\mu)\}\big] = \Delta^2\EE_\theta[X_\mu]. \label{eq:second-moment}
\end{align}
By Chebyshev's inequality, for any $\beta > 0$,
\begin{align*}
    \PP_{\theta}(I_2 > \beta) \leq \frac{\EE_\theta[I_2^2]}{\beta^2} = \frac{\Delta^2\EE_\theta[X_\mu]}{\beta^2}.
\end{align*}
Combining the bounds on $I_1$ and $I_2$, and setting $\beta = \Delta \sqrt{2T}$ and $\gamma = \beta + T\Delta^2 /2$, we obtain
\begin{align}
    \PP_{\theta}\bigg(\log \frac{\ud\PP_{\theta}}{\ud\PP_{\mu}}  > \gamma \bigg) \leq \PP_{\theta}(I_2 > \beta) \leq \frac{\EE_\theta[X_\mu]}{2T}. \label{eq:llr-tail}
\end{align}
Plugging this into~\eqref{eq:lower-bound-change-of-measure}, we obtain
\begin{align*}
    \EE_{\mu}[X_{\mu}] & \geq \exp \bigg(-\beta-\frac{T\Delta^2}{2}\bigg)   \bigg[ \EE_{\theta}[X_{\mu}] - T \PP_{\theta}\bigg(\log \frac{\ud\PP_{\theta}}{\ud\PP_{\mu}}  > \gamma \bigg)\bigg] \\
    & \geq \frac{1}{2}\exp \bigg(-\beta-\frac{T\Delta^2}{2}\bigg) \EE_{\theta}[X_{\mu}].
\end{align*}
Summing over all $\mu \in \cV_A$, we obtain
\begin{align*}
    \sum_{\mu \in \cV_A} \EE_{\mu}[X_{\mu}] & \geq \frac{1}{2}\exp \bigg(-\beta-\frac{T\Delta^2}{2}\bigg) \sum_{\mu \in \cV_A} \EE_{\theta}[X_{\mu}] \\
    & = \frac{1}{2}\exp \bigg(-\beta-\frac{T\Delta^2}{2}\bigg) \sum_{\mu \in \cV_A} \sum_{a \in \asubopt(\mu)} \EE_{\theta}[N_{a}(T)] \\
    & = \frac{1}{2}\exp \bigg(-\beta-\frac{T\Delta^2}{2}\bigg) \sum_{a \in \cA} \sum_{\mu:a \in \asubopt(\mu)}  \EE_{\theta}[N_{a}(T)] \\
    & = \frac{1}{2}\exp \bigg(-\beta-\frac{T\Delta^2}{2}\bigg) T \binom{K-1}{K-A-1},
\end{align*}
where the last equality holds since $\sum_{a \in \cA} N_{a}(T) = T$ and $|\{\mu:a \in \asubopt(\mu)\}| = \binom{K-1}{K-A-1}$ for every $a \in \cA$. Since the maximum is at least the average and $|\cV_A| = \binom{K}{K-A}$, we obtain
\begin{align*}
    \sup_{\mu \in \cV_A} \EE_{\mu}[X_{\mu}] \geq \frac{T}{2}\exp \bigg(-\beta-\frac{T\Delta^2}{2}\bigg) \binom{K}{K-A}^{-1}\binom{K-1}{K-A-1} = \frac{(K-A)T}{2K} \exp \bigg(-\beta-\frac{T\Delta^2}{2}\bigg).
\end{align*}
Since $\regret_{\mu}(T) = \Delta\,\EE_{\mu}[X_{\mu}]$, it follows that
\begin{align*}
    \sup_{\mu \in \cV_A} \regret_{\mu}(T) \geq \frac{(K-A)T\Delta}{2K} \exp \bigg(-\beta-\frac{T\Delta^2}{2}\bigg).
\end{align*}
Finally, choosing $\Delta = 1/(2\sqrt{T}) \leq 1/2$ gives $\beta = \Delta\sqrt{2T} = 1/\sqrt{2}$ and $T\Delta^2/2 = 1/8$, which leads to
\begin{align*}
    \sup_{\mu \in \cV_A} \regret_{\mu}(T) \geq \frac{e^{-1/8 - 1/\sqrt{2}}}{4} \cdot \frac{K-A}{K}\sqrt{T} = \Omega\bigg(\frac{K-A}{K}\sqrt{T}\bigg),
\end{align*}
for any algorithm $\alg$, which finishes the proof.
\end{proof}

\begin{remark}[Role of the second moment]
The proof differs from that of \citet[Theorem~5.2]{ji2026bandits} only in the tail bound~\eqref{eq:llr-tail} for $I_2$. \citet{ji2026bandits} construct an exponential supermartingale from $M_t$ and use the resulting sub-Gaussian tail $\PP_\theta(I_2 \geq \beta) \leq \exp(-\beta^2/(2T\Delta^2))$. Since $\EE_\theta[X_\mu]$ can be as small as $(K-A)T/K$, the additive penalty $T\PP_\theta(I_2 \geq \beta)$ in~\eqref{eq:lower-bound-change-of-measure} is negligible only when this tail is $O(K^{-1})$, which requires $\beta \gtrsim \Delta\sqrt{T\log K}$ and hence $\Delta \lesssim (T\log K)^{-1/2}$. Instead, the exact second moment~\eqref{eq:second-moment} yields a tail bound proportional to $\EE_\theta[X_\mu]$, so that the penalty removes at most half of $\EE_\theta[X_\mu]$ for every $\mu$, which permits $\Delta = 1/(2\sqrt{T})$.
\end{remark}

\section{Auxiliary Lemmas}\label{app:auxiliary}


We start with the guarantee of MOSS~\citep{audibert2009minimax}, the standard minimax optimal algorithm for MABs.

\begin{theorem}[Theorem~9.1, \citealt{lattimore2020bandit}]\label{thm:moss}
For $\ell$ arms with $1$-sub-Gaussian reward noise and horizon $T \geq \ell$, \moss{} satisfies
\begin{align*}
    \EE\bigg[\sum_{t=1}^T \big(r^*_\cB - r(a_t)\big)\bigg] \leq 39\sqrt{\ell T} + \sum_{a \in \cB}\big(r^*_\cB - r(a)\big), \qquad r^*_\cB = \max_{a \in \cB} r(a), \quad |\cB| = \ell.
\end{align*}
\end{theorem}

When the horizon $T$ is smaller than the number of candidates $\ell$, we adopt the convention that \moss{} plays an arbitrary candidate for all $T$ rounds. Under this convention, if all candidate means belong to $[0,1]$ and $T \geq \ell$, then the gap sum in Theorem~\ref{thm:moss} is at most $\ell \leq \sqrt{\ell T}$; if $T < \ell$, then the regret is at most $T \leq \sqrt{\ell T}$. We summarize this in the following corollary.

\begin{corollary}\label{cor:moss-all-budget}
If all candidate means belong to $[0,1]$, \moss{} with the above convention incurs regret at most $40\sqrt{\ell T}$ relative to the best candidate, for every integer $T \geq 1$.
\end{corollary}


\begin{lemma}[Proposition~33.2, \citealt{lattimore2020bandit}]\label{lem:random-recommendation}
After any $T$-round bandit algorithm, choose $I = a_U$ with $U \sim \Unif([T])$ independent of the trajectory. Then $\EE[\Delta(I)] = T^{-1}\EE\big[\sum_{t=1}^T \Delta(a_t)\big]$.
\end{lemma}

We also need the following classical result from information theory, known as the Bretagnolle--Huber inequality, which is a standard tool for proving bandit lower bounds.



\begin{lemma}[Theorem 14.2, \citealt{lattimore2020bandit}]\label{lem:bretagnolle-huber}
Let $\PP, \QQ$ be probability measures on the same measurable space. Then for every measurable event $\cE$,
\begin{align*}
    \PP(\cE) + \QQ(\cE^\complement) \geq \frac{1}{2}\exp\big(-\KL(\PP\|\QQ)\big).
\end{align*}
\end{lemma}

We also need the following multiplicative change-of-measure lemma, which is useful for lower bounds with multiple optimal arms.

\begin{lemma}[Proposition~B.1, \citealt{ji2026bandits}]\label{lem:change-of-measure}
Let $(\Omega,\cG)$ be a measurable space, and let $\PP$ and $\QQ$ be probability measures on $(\Omega,\cG)$ satisfying $\PP\ll\QQ$. Define the log-likelihood ratio $L = \log(\ud\PP/\ud\QQ)$. Then, for every $\cG$-measurable random variable $X:\Omega\to[0,b]$ and every $\gamma\in\RR$,
\begin{align}
    \EE_{\PP}[X] \leq e^\gamma\EE_{\QQ}[X] +  b\PP(L>\gamma).
    \label{eq:change-of-measure}
\end{align}
Equivalently,
\begin{align}
    \EE_{\QQ}[X] \geq e^{-\gamma} \big[ \EE_{\PP}[X] - b\PP(L>\gamma)\big].
    \label{eq:change-of-measure-lower}
\end{align}
\end{lemma}


Finally, we need the following technical lemma, which solves the contractions arising in the proofs of Theorems~\ref{thm:upper-sparse} and~\ref{thm:upper-dense}.

\begin{lemma}\label{lem:epoch-contraction}
Let $H \geq 0$ be an integer, $\rho \in [0, 1/\sqrt{2})$, and $\beta \geq 0$. Suppose that the nonnegative numbers $g_0, g_1, \ldots, g_H$ satisfy
\begin{align*}
    g_i \leq \rho\, g_{i-1} + \frac{\beta}{\sqrt{2^i}}, \qquad i \in [H].
\end{align*}
Let $D := \max\{g_0, \beta/(1 - \sqrt{2}\rho)\}$. Then $2^{i/2} g_i \leq D$ for every $i = 0, 1, \ldots, H$, and
\begin{align*}
    \sum_{i=0}^H 2^i g_i \leq (2 + \sqrt{2})\, D\, 2^{H/2}.
\end{align*}
\end{lemma}

\begin{proof}
Multiplying the assumed inequality by $2^{i/2}$ gives
\begin{align*}
    2^{i/2} g_i \leq \sqrt{2}\rho \cdot 2^{(i-1)/2} g_{i-1} + \beta, \qquad i \in [H].
\end{align*}
We prove $2^{i/2} g_i \leq D$ by induction on $i$. The base case $i = 0$ holds since $g_0 \leq D$. If $2^{(i-1)/2} g_{i-1} \leq D$, then, since $\beta \leq (1 - \sqrt{2}\rho) D$, the inequality above gives $2^{i/2} g_i \leq \sqrt{2}\rho D + (1 - \sqrt{2}\rho) D = D$. Consequently,
\begin{align*}
    \sum_{i=0}^H 2^i g_i \leq D \sum_{i=0}^H 2^{i/2} = D\,\frac{2^{(H+1)/2} - 1}{\sqrt{2} - 1} \leq \frac{\sqrt{2}}{\sqrt{2} - 1}\, D\, 2^{H/2} = (2 + \sqrt{2})\, D\, 2^{H/2},
\end{align*}
which finishes the proof.
\end{proof}

\bibliographystyle{ims}
\bibliography{reference}

\end{document}